\documentclass[11pt]{article}
\usepackage[table]{xcolor}
\usepackage[preprint]{acl}
\usepackage{times}
\usepackage{latexsym}
\usepackage[T1]{fontenc}
\usepackage[utf8]{inputenc}
\usepackage{microtype}
\usepackage{amsmath}
\usepackage{graphicx}
\usepackage{booktabs}
\usepackage[table]{xcolor}
\usepackage{pgfplots}
\pgfplotsset{compat=1.18}
\usetikzlibrary{positioning, calc, arrows.meta, decorations.pathreplacing}
\usepackage{subcaption}
\usepackage{placeins}
\definecolor{instep}{HTML}{B2B9F4}
\definecolor{instepdark}{HTML}{6873D5}
\colorlet{oursrow}{instep!35}
\definecolor{prmcol}{HTML}{B64342}
\definecolor{rpcol}{HTML}{42949E}
\definecolor{neutral}{HTML}{CFCECE}
\definecolor{neutraldark}{HTML}{767676}
\definecolor{errcol}{HTML}{B64342}   %
\definecolor{errfill}{HTML}{F6CFCB}
\definecolor{gaincol}{HTML}{2E8B57}  %
\definecolor{okfill}{HTML}{8BCF8B}   %
\pgfplotsset{every axis/.append style={
    axis x line*=bottom, axis y line*=left,
    axis line style={line width=0.7pt, black},
    tick style={line width=0.7pt, black}, tick align=outside, major tick length=2.5pt,
    legend style={draw=none, fill=none},
}}
\tikzset{
    txt/.style={draw=black, fill=white, line width=0.6pt, minimum height=6.5mm, inner sep=2.5pt},
    rd/.style={draw=black, fill=instep, line width=0.6pt, minimum height=6.5mm, minimum width=7mm,
               inner sep=1pt},
    mk/.style={draw=black, fill=instep!35, line width=0.6pt, minimum height=6.5mm,
               minimum width=7mm, inner sep=1pt},
    bad/.style={fill=errfill},
    sees/.style={-{Stealth[length=1.4mm]}, neutraldark, line width=0.5pt},
    seesr/.style={-{Stealth[length=1.4mm]}, instepdark, line width=0.7pt},
    flow/.style={-{Stealth[length=1.4mm]}, black, line width=0.6pt},
}

\newsavebox{\fitbox}
\newcommand{\fitto}[2]{\sbox{\fitbox}{#2}\ifdim\wd\fitbox>#1\resizebox{#1}{!}{\usebox{\fitbox}}\else\usebox{\fitbox}\fi}
\newcommand{\fitcol}[1]{\fitto{\columnwidth}{#1}}
\newcommand{\fitpage}[1]{\fitto{\textwidth}{#1}}

\title{InStep: Inline Non-intrusive Step Token for Error Prediction}
\author{Djalil Chikhi \and Amal Zouaq \\
  Polytechnique Montr\'eal \quad Mila - Quebec AI Institute \quad LAMA-WeST Lab}

\begin{document}

\makeatletter
\def\ps@preprint{\let\@mkboth\@gobbletwo\let\@oddhead\@empty\let\@evenhead\@empty
  \def\@oddfoot{\normalfont\rlap{\small\textit{Preprint}}\hfil\thepage\hfil}\let\@evenfoot\@oddfoot}
\makeatother
\maketitle
\thispagestyle{preprint}
\begin{abstract}
One wrong step can spoil a whole reasoning trace. Checking steps generally requires running a second model, a process reward model (PRM), over the finished trace. The hidden states of the model writing the trace carry signs of whether a step is correct, but they are made to predict the next token, not to judge the step.
We present InStep (Inline Non-intrusive Step Token for Error Prediction), a lightweight probe that has the frozen model judge each step as soon as it is written. It adds two trained tokens per step, one that marks where the step starts and one from which the verdict is read, with 0.31M trained parameters.
On the ReProbe benchmark, InStep beats every other probe and PRM on average, with 0.652 PR-AUC against 0.604 for ReProbe, which has 26 times more parameters. Up to the first error of a trace it is on par with the strongest 7B PRM, and after it, InStep leads the PRMs and ReProbe. It comes close to that PRM on ProcessBench's human labels. At test time, it selects answers as well as that PRM in a fraction of the time and gives the lowest risk when unreliable traces are set aside. %

\end{abstract}

\section{Introduction}
\label{sec:intro}

Chain-of-thought (CoT) reasoning has become necessary to get the best out of language models on hard
problems~\citep{wei2022cot,deepseek2025r1}. It comes with a limitation, as one wrong step can lead
the rest of the chain and the answer astray~\citep{lightman2023verify}. The chain has also become a tool for
interpretability, a lens on what goes on inside the model, as long as it is faithful to that
computation~\citep{turpin2023unfaithful,lanham2023faithfulness}. In both cases, we need to know
whether a given step is correct, because verifying steps lets us reach a good final answer through a
sound chain and points to the steps that need special attention.

Three lines of work evaluate the steps of a CoT. The first is composed of process reward models (PRMs), which are separate models trained on step labels~\citep{lightman2023verify,wang2024mathshepherd,zhang2025lessons} that verify the correctness of the CoT. PRMs are accurate, but they hold billions of parameters and read the whole trace. The second needs no other model and reads the confidence of the reasoning model in its own tokens~\citep{fadeeva2023polygraph,kadavath2022know,fu2025deepconf}. The third trains lightweight probes on the hidden states of that model~\citep{zhang2025know,liang2026step,ni2026reprobe}, and these now compete with PRMs. What changes from one probe to another is the state chosen to represent a step, either its last token~\citep{liang2026step} or a pool of all its tokens~\citep{ni2026reprobe}. Yet those states were produced for next-token generation, and nothing in the frozen model was trained to judge the step.

This raises three research questions:

RQ1. Can a frozen model be queried directly about the correctness of the step it has just generated, without altering its output?

RQ2. Does direct self-querying separate incorrect steps more accurately than probes over existing hidden states, and on par with a trained PRM?

RQ3. Are these step-level judgments actionable in standard verifier workflows, specifically for locating the first error in a derivation and ranking candidate solutions at test time?

To answer these research questions, we present InStep: Inline Non-intrusive Step Token for Error Prediction. %
After each step, InStep adds a trained \emph{step token}, and a linear head on its final state gives the probability that the step is incorrect. A second one, the marker, only shows it where the step starts. No text token attends to them, so generation remains unchanged. %
Our contributions are as follows. \begin{itemize}\setlength{\itemsep}{1pt}\setlength{\parskip}{0pt}
\item We introduce InStep, a method based on a step token through which a frozen model judges each of its own steps while it writes, with 0.31M trained parameters on Qwen3-8B~\citep{yang2025qwen3}, and we evaluate it on four models from 1.7B to 32B parameters.
\item We show that InStep detects incorrect steps better than existing probes and PRMs on the ReProbe benchmark~\citep{ni2026reprobe}, and that it finds first errors nearly as well as the strongest 7B PRM, Qwen2.5-Math-PRM-7B~\citep{zhang2025lessons}, on ProcessBench~\citep{zheng2025processbench}.
\item We show that InStep can rank candidate solutions at test time (best-of-$N$ and beam search) as well as Qwen2.5-Math-PRM-7B, a separate 7B model fine-tuned as a verifier, without a second model and for a fraction of the verification time.
\end{itemize} %

\section{Related work}
\label{sec:related}
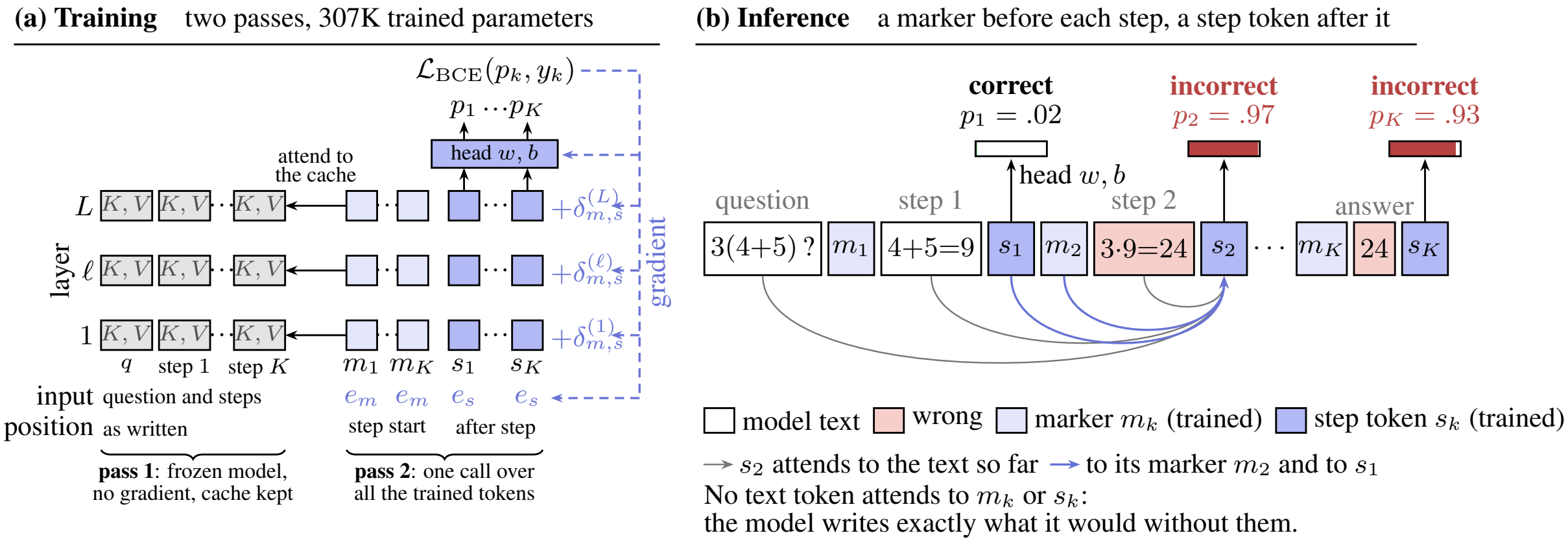
\begin{figure*}[t]
\centering
\fitpage{\begin{tikzpicture}[x=0.9cm, y=1cm, font=\footnotesize]
  \node[anchor=north west, inner sep=0pt, font=\small] at (0, 5.75)
    {\textbf{(a) Training}\quad two passes, 307K trained parameters};
  \node[anchor=north west, inner sep=0pt, font=\small] at (8.6, 5.75)
    {\textbf{(b) Inference}\quad a marker before each step, a step token after it};
  \draw[line width=0.6pt] (0, 5.32) -- (8.15, 5.32);
  \draw[line width=0.6pt] (8.6, 5.32) -- (17.7, 5.32);

  \begin{scope}[shift={(8.6, 0)}]
  \begin{scope}[node distance=0.6mm, font=\small,
      txt/.append style={minimum height=6mm, inner sep=2pt},
      rd/.append style={minimum height=6mm, minimum width=5.2mm, inner sep=0.5pt},
      mk/.append style={minimum height=6mm, minimum width=5.2mm, inner sep=0.5pt}]
    \node[txt, anchor=west] (q) at (0.1, 3.0) {$3(4{+}5)$\,?};
    \node[mk, right=of q] (m1) {$m_1$};
    \node[txt, right=of m1] (s1) {$4{+}5{=}9$};
    \node[rd, right=of s1] (r1) {$s_1$};
    \node[mk, right=of r1] (m2) {$m_2$};
    \node[txt, bad, right=of m2] (s2) {$3{\cdot}9{=}24$};
    \node[rd, right=of s2] (r2) {$s_2$};
    \node[right=0.3mm of r2, inner sep=0.5pt] (dots) {$\cdots$};
    \node[mk, right=0.3mm of dots] (mK) {$m_K$};
    \node[txt, bad, right=of mK] (sK) {$24$};
    \node[rd, right=of sK] (rK) {$s_K$};
  \end{scope}
  \foreach \n/\l in {q/question, s1/step 1, s2/step 2, sK/answer}
    \node[above=0.3mm of \n, inner sep=1pt, font=\footnotesize, text=neutraldark] {\l};

  \foreach \k/\v/\w/\c/\g/\t in {1/.02/0.02/black/okfill/correct, 2/.97/0.97/errcol/errcol/incorrect,
                                 K/.93/0.93/errcol/errcol/incorrect} {
    \draw[flow] (r\k.north) -- (r\k |- 0, 4.02);
    \fill[\g] ($(r\k |- 0, 4.05) + (-0.45, 0)$) rectangle +(0.9*\w, 0.17);
    \draw[line width=0.6pt] ($(r\k |- 0, 4.05) + (-0.45, 0)$) rectangle +(0.9, 0.17);
    \node[inner sep=0pt, text=\c] at (r\k |- 0, 4.5) {$p_\k = \v$};
    \node[inner sep=0pt, text=\c, font=\footnotesize\bfseries] at (r\k |- 0, 4.86) {\t};
  }
  \node[anchor=west, inner sep=2.5pt, font=\footnotesize] at (r1 |- 0, 3.82) {head $w, b$};

  \foreach \t/\d in {q/13, s1/10, s2/4.5}
    \draw[sees] (\t.south) .. controls +(0, -\d mm) and +(0, -\d mm) .. (r2.south);
  \foreach \t/\d in {r1/10, m2/8}
    \draw[seesr] (\t.south) .. controls +(0, -\d mm) and +(0, -\d mm) .. (r2.south);

  \node[txt, minimum height=2.8mm, minimum width=3.4mm, anchor=west] (lt) at (0.1, 1.05) {};
  \node[right=0.4mm of lt, inner sep=1pt, font=\footnotesize] (ltl) {model text};
  \node[txt, bad, minimum height=2.8mm, minimum width=3.4mm, right=1mm of ltl] (lb) {};
  \node[right=0.4mm of lb, inner sep=1pt, font=\footnotesize] (lbl) {wrong};
  \node[mk, minimum height=2.8mm, minimum width=3.4mm, right=1mm of lbl] (lm) {};
  \node[right=0.4mm of lm, inner sep=1pt, font=\footnotesize] (lml) {marker $m_k$ (trained)};
  \node[rd, minimum height=2.8mm, minimum width=3.4mm, right=1mm of lml] (lr) {};
  \node[right=0.4mm of lr, inner sep=1pt, font=\footnotesize] (lrl) {step token $s_k$ (trained)};
  \draw[sees] (0.1, 0.55) -- +(0.38, 0) node[right, inner sep=1.5pt, font=\footnotesize, text=black] (la)
    {$s_2$ attends to the text so far};
  \draw[seesr] ($(la.east) + (0.08, 0)$) -- +(0.38, 0) node[right, inner sep=1.5pt, font=\footnotesize, text=black]
    {to its marker $m_2$ and to $s_1$};
  \node[anchor=west, inner sep=0pt, font=\footnotesize, align=left] at (0.1, 0.02)
    {No text token attends to $m_k$ or $s_k$:\\[-1pt] the model writes exactly what it would without them.};

  \end{scope}

  \begin{scope}[shift={(1.10, 1.85)}, xscale=0.86, yscale=1.05]
    \def\h{0.32}
    \foreach \n/\a/\b in {q/0/0.75, \text{step }1/0.85/1.6, \text{step }K/1.95/2.7} {
      \foreach \y in {0, 0.7, 1.4}
        \draw[line width=0.6pt, fill=neutral!55] (\a, \y) rectangle (\b, \y + \h)
          node[midway, font=\scriptsize, black!70] {$K,V$};
      \node[below, inner sep=2pt, font=\scriptsize] at ({(\a + \b)/2}, -0.02) {$\n$};
    }
    \foreach \n/\a/\f in {m_1/3.6/instep!35, m_K/4.35/instep!35, s_1/5.1/instep, s_K/6.03/instep} {
      \foreach \y in {0, 0.7, 1.4}
        \draw[line width=0.6pt, fill=\f] (\a, \y) rectangle (\a + 0.45, \y + \h);
      \node[below, inner sep=2pt] at (\a + 0.225, -0.02) {$\n$};
    }
    \foreach \x in {1.775, 4.2, 5.79}
      \foreach \y in {0, 0.7, 1.4}
        \node[inner sep=0] at (\x, \y + \h/2) {$\cdot\!\cdot\!\cdot$};
    \foreach \y/\l in {0/1, 0.7/\ell, 1.4/L}
      \node[anchor=east, inner sep=1.5pt] at (-0.03, \y + \h/2) {$\l$};
    \node[rotate=90, anchor=south, inner sep=1pt] at (-0.33, 0.86) {layer};
    \foreach \y/\l in {0/1, 0.7/\ell, 1.4/L} {
      \draw[flow] (3.6, \y + \h/2) -- (2.7, \y + \h/2);
      \node[anchor=west, inner sep=1pt, instepdark] at (6.54, \y + \h/2) {$+\delta^{(\l)}_{m,s}$};
    }
    \node[align=center, inner sep=1pt, font=\scriptsize] at (3.15, 2.0) {attend to\\[-2pt]the cache};
    \node[anchor=east, inner sep=1.5pt] at (-0.03, -0.52) {input};
    \node[anchor=east, inner sep=1.5pt] at (-0.03, -0.85) {position};
    \node[anchor=west, inner sep=0pt, font=\scriptsize] at (0.02, -0.52) {question and steps};
    \node[anchor=west, inner sep=0pt, font=\scriptsize] at (0.02, -0.85) {as written};
    \node[font=\scriptsize, inner sep=0pt] at (4.2, -0.85) {step start}; \node[font=\scriptsize, inner sep=0pt] at (5.79, -0.85) {after step};
    \foreach \e/\p/\a in {e_m/{}/3.6, e_m/{}/4.35, e_s/{}/5.1, e_s/{}/6.03} {
      \node[instepdark] at (\a + 0.225, -0.52) {$\e$};
      \node[font=\scriptsize] at (\a + 0.225, -0.85) {$\p$};
    }
    \draw[line width=0.6pt, fill=instep] (4.85, 1.97) rectangle (6.7, 2.27) node[midway, font=\scriptsize] {head $w, b$};
    \foreach \a/\k in {5.1/1, 6.03/K} {
      \draw[flow] (\a + 0.225, 1.4 + \h) -- (\a + 0.225, 1.97);
      \draw[flow] (\a + 0.225, 2.27) -- (\a + 0.225, 2.47);
      \node[inner sep=1pt] at (\a + 0.225, 2.6) {$p_\k$};
    }
    \node[inner sep=1pt] at (5.79, 2.6) {$\cdot\!\cdot\!\cdot$};
    \node[inner sep=1.5pt] (loss) at (5.79, 3.02) {$\mathcal{L}_{\mathrm{BCE}}(p_k, y_k)$};
    \begin{scope}[instepdark, densely dashed, line width=0.7pt]
      \draw (loss.east) -| (7.9, -0.52);
      \draw[-{Stealth[length=1.3mm]}] (7.9, 2.11) -- (6.76, 2.11);
      \foreach \y in {0, 0.7, 1.4}
        \draw[-{Stealth[length=1.3mm]}] (7.9, \y + \h/2) -- (7.48, \y + \h/2);
      \draw[-{Stealth[length=1.3mm]}] (7.9, -0.52) -- (6.6, -0.52);
    \end{scope}
    \node[instepdark, rotate=90, anchor=north, inner sep=1.5pt] at (7.92, 0.95) {gradient};
    \draw[decorate, decoration={brace, mirror, amplitude=3pt}, line width=0.6pt]
      (0, -1.08) -- (2.7, -1.08) node[midway, below=3pt, align=center, inner sep=1pt, font=\scriptsize]
      {\textbf{pass 1}: frozen model,\\[-1pt] no gradient, cache kept};
    \draw[decorate, decoration={brace, mirror, amplitude=3pt}, line width=0.6pt]
      (3.6, -1.08) -- (6.48, -1.08) node[midway, below=3pt, align=center, inner sep=1pt, font=\scriptsize]
      {\textbf{pass 2}: one call over\\[-1pt] all the trained tokens};
  \end{scope}
\end{tikzpicture}}
{\phantomsubcaption\label{fig:method-train}}{\phantomsubcaption\label{fig:method-trace}}
\caption{InStep on a frozen model. Purple marks everything that is trained: the step token, from which the score is read, the marker, which only shows it where the step starts, their
  per-layer offsets ($\delta_m^{(\ell)}$ for the markers, $\delta_s^{(\ell)}$ for the step tokens) and the head. (a)~Training: two forward passes over a trace of $K$ steps, with the position given to each token on the bottom row. Pass~1 runs the frozen model over the text and keeps its cache, and pass~2 runs every trained token in one call, all markers sharing the embedding $e_m$ and all step tokens $e_s$. The gradient reaches only the trained parameters, 307{,}201 on Qwen3-8B. (b)~Inference. After step $k$ the step token $s_k$ gives $p_k$, the probability that the step is incorrect; here the wrong step and the answer it leads to (red) are flagged. Arcs show what $s_2$ attends to; no text token attends to a trained token, so generation is unchanged.}
\label{fig:method}
\end{figure*}

Step correctness has traditionally been judged from the outside by a second model that reads the
text. Process reward models are fine-tuned on step labels that usually stop at the first error of a solution~\citep{lightman2023verify,zhang2025lessons}, so they learn to find that error but not to judge the steps after it. Generative verifiers critique each step in natural language~\citep{zhang2024genverifier}. A
cheaper line of work asks the reasoning model itself. Its token confidence already flags weak
traces~\citep{fu2025deepconf}, and its hidden states encode whether intermediate results are
correct~\citep{zhang2025know}. Lightweight probes turn this into step-level
detectors~\citep{liang2026step,ni2026reprobe}, while step-level sparse autoencoders and attribution graphs make the
signal interpretable~\citep{yang2026ssae,zhao2025crv}.

These probes all read states that the model computed for next token generation.
The simplest representation of a step is the state of its last token. STEP trains a small MLP on it to predict whether the whole trace will end in the right answer, and stops unpromising traces early during generation~\citep{liang2026step}. ReProbe represents the step by all its tokens and trains a transformer head over features saved while the model generates the trace, either the hidden states of all its layers or the attention weights and output logits of each token.
With 8.1M parameters on Qwen3-8B, it matches or exceeds PRMs up to 810 times larger on its step
benchmark~\citep{ni2026reprobe}. To our knowledge, ReProbe is the highest scoring lightweight probe. InStep also keeps the base model frozen, but rather than reading existing hidden states, it introduces a dedicated per-step token which serves solely to judge that step. This addresses a limitation of ReProbe, whose features were computed to predict the next token, so that its head can only read what generation left behind.

Similarly to InStep, recent verifiers append a learned token to the generated text, and since no token of that text attends to it, the output of the model is unchanged. ScratchProbe trains the embedding of an appended readout token for
answer-level confidence~\citep{seifi2026scratchprobe}; One-Token Verification adds a learnable token
with low-rank adapters that estimates, from any prefix, whether the reasoning will end correct~\citep{zhuang2026otv}; STOP appends a
token, with adapters active only there, to prune parallel reasoning paths early~\citep{bi2026stop}; and
speculative probing appends a trained soft prompt to reuse the speculative-decoding module as a
classifier~\citep{zhang2026speculative}. InStep shares this principle and differs from these methods on two points. It evaluates every step of a trace as it is written, where they score a whole trace or its final answer, and it trains no weight of the model, where One-Token Verification and STOP rely on low-rank adapters.  %
Unlike ScratchProbe, which trains only the input embedding of its token, InStep also adds a trained offset at every layer to the states of its own tokens (Section~\ref{sec:method-offsets}). Section~\ref{sec:analysis-ablations} compares the two designs.

At test time, a step verifier is used either to re-rank sampled solutions or to guide search~\citep{snell2024scaling}. %
Supervision for step verifiers has progressed from human annotations~\citep{lightman2023verify} to Monte Carlo rollouts~\citep{wang2024mathshepherd}, LLM judges~\citep{zhang2025lessons}, and self-supervision~\citep{ni2026reprobe}.
We train InStep on human,
judge and self labels (Section~\ref{sec:setup-benchmarks}) and follow it into both uses. %

\section{InStep}
\label{sec:method}

The architecture of InStep (Inline Non-intrusive Step Token for Error Prediction) is shown in Figure~\ref{fig:method}.
A frozen decoder-only transformer with $L$ layers and width $d$ writes a trace $x$: a question $q$ followed by $K$ steps
(one per line, or one per sentence when the model writes free-form thinking), where step $k$ carries a label $y_k$, 1 if it is incorrect and 0 otherwise. We want a
score $p_k$ for every step, drawn from the model's own computation, without changing what the model
writes. InStep runs \emph{inline}, inside the model's forward pass over
its own cache; it is \emph{non-intrusive}, since no text token ever attends to it; it adds a
\emph{step token} after each step, helped by a marker at the start of the step and by trained offsets at every layer; and the head on that token performs \emph{error prediction}, the
probability that the step is incorrect.

We present the step token and its marker (Section~\ref{sec:method-read}), their per-layer offsets (Section~\ref{sec:method-offsets}), how they are trained (Section~\ref{sec:method-training}) and how InStep is used once trained (Section~\ref{sec:method-use}).

\subsection{Step and Marker tokens}
\label{sec:method-read}
InStep adds two trained tokens for each step of a trace. The \emph{step token} $s_k$ is placed right after the last token of step $k$, and the correctness of the step is read from it. The \emph{step-start marker} $m_k$ is only there to help it. It takes the position of the step's first token and shows $s_k$ where its step begins. Neither token is part of the generated text, and no text token attends to them.

When the model finishes writing step $k$, InStep has it judge that step before writing the next one. It
appends $s_k$ to the model's key/value cache, runs it through the frozen layers, and keeps its final hidden state $h_{s_k}$. The step token is then removed from the cache, so that the next text token is generated as if $s_k$ had never been there
(Figure~\ref{fig:method-trace}). Because no text token ever attends to $s_k$, the trace and its hidden
states stay exactly those the model computes without InStep. The input embeddings of the two tokens are trained and shared by all steps. The step token's, $e_s$, starts as the model's own embedding of the word ``correct'', and the marker's, $e_m$, as that of the word ``step'' (Appendix~\ref{app:implementation}). Let $w$ and $b$ be the weights and the bias of a linear head. The score of step $k$ is
\begin{equation}
  \label{eq:score}
  p_k = \sigma\!\left(w^{\top} h_{s_k} + b\right).
\end{equation}

Two additions give the step token a sense of where it stands in the trace: i) the step tokens are
\emph{chained}, meaning that $s_k$ also attends to the earlier step tokens $s_1, \dots, s_{k-1}$, which stay in a
side cache that the text never sees.
ii) The marker $m_k$ is attended to solely by $s_k$, and plays the role of a verifier prompt that separates the solution so far from the step under evaluation. Let $x_{<k}$ be the question and the steps before step $k$, and $x_{\le k}$ the same text with step $k$ included. The two trained tokens attend to
\begin{equation}
\label{eq:mask}
\begin{aligned}
  \mathcal{A}(m_k) &= x_{<k} \cup \{m_k\}, \\
  \mathcal{A}(s_k) &= x_{\le k} \cup \{m_k, s_1, \dots, s_k\},
\end{aligned}
\end{equation}
so a step is judged from the trace up to its own end, never from the steps after it. %
Both additions are optional parts of the design, and Section~\ref{sec:analysis-ablations} measures on which models they are useful.

\subsection{Per-layer offsets}
\label{sec:method-offsets}
The third trained component of InStep is a set of \emph{per-layer offsets}. For every layer $\ell$ of the model, a trained vector $\delta_s^{(\ell)}$ of size $d$ is added to the output of layer $\ell$ at each step-token position, and a second vector $\delta_m^{(\ell)}$ at each marker position. The input embedding sets the state of each of the two trained tokens only once, at the entrance of the first layer, after which the frozen layers process it like any other state. The offsets are vectors of the same size that adjust this state after every layer. Let $f_\ell$ be the frozen layer $\ell$, $h^{(\ell)}_{s_k}$ the state of the step token after that layer, and $h^{(\ell)}$ the states of all the tokens that $s_k$ attends to, itself included. Then
\begin{equation}
\label{eq:offsets}
  h^{(\ell)}_{s_k} = f_\ell\big(h^{(\ell-1)}\big)_{s_k} + \delta_s^{(\ell)}, \qquad h^{(0)}_{s_k} = e_s,
\end{equation}
where the offsets, like the embeddings, are shared by all steps. The marker follows the same update with $e_m$ and $\delta_m^{(\ell)}$. Our hypothesis is that the correctness of a step is not encoded at a single depth, and the offsets let the two tokens adjust their own computation at every layer.

Overall, the trained parameters of InStep are $\theta = \{e_s, e_m, \delta_s^{(1..L)}, \delta_m^{(1..L)}, w, b\}$. With one embedding and $L$ offsets per token, and $d + 1$ values in the head, this amounts to $2d(L+1) + d + 1$ parameters, 307{,}201 for Qwen3-8B ($d = 4096$, $L = 36$).

\subsection{Training}
\label{sec:method-training}
Because no text token attends to a marker or step token, the hidden states of the text do not depend on the trained parameters $\theta$, a property we exploit to keep training inexpensive (Figure~\ref{fig:method-train}). Each batch of
traces goes once through the frozen model, without gradients, over the question and all $K$
steps in the model's prompt format, and the key/value cache of every layer is kept. A second forward
call, the \emph{step-token pass}, then takes as input the trained tokens of each trace, $m_1, \dots, m_K$ and $s_1, \dots, s_K$. These tokens are not inserted into the text. They are processed after the text, whose keys and values are read from the cache, and their position ids place them in the trace ($m_k$ at the first token of step $k$, $s_k$ right after
the last token of step $k$). A block attention mask gives each one the visibility described above, and the offsets
are added at every layer as in Equation~\ref{eq:offsets}. The linear head of Equation~\ref{eq:score} scores the final state of every step token. Let $N$ be the number of labelled steps in the batch and $y_k$ the label of step $k$, 1 if it is incorrect and 0 otherwise. The loss is the binary cross-entropy
\begin{equation}
  \mathcal{L}(\theta) = -\frac{1}{N} \sum_{k} \Big[ y_k \log p_k + (1 - y_k) \log (1 - p_k) \Big].
\end{equation}
Gradients flow through the step-token pass only, since the cache is a constant, and update $\theta$.

All the steps of a trace are thus trained from a single pass over its text. This two-pass scheme is exact, giving the states of a single pass with the trained tokens in the text (Appendix~\ref{app:implementation}).

Training runs AdamW~\citep{loshchilov2019adamw} for one epoch, as more epochs do not help on Qwen3-8B, under a OneCycle
schedule~\citep{smith2019superconvergence} with a peak learning rate of $3\times10^{-3}$ (Appendix~\ref{app:hyperparameters}).

\subsection{Inference}
\label{sec:method-use}
At inference, InStep works in two settings. \emph{Online}, it scores each step as the model writes it, before the next one begins. The model processes $m_k$ when step $k$ starts and $s_k$ when it ends, each as one extra token over the live cache, and both stay in the side
cache where the text never sees them. Section~\ref{sec:results-cost} measures the latency that this online setting adds.
\emph{Offline}, on a finished trace such as a candidate to rank, InStep reads the text once, then runs the step-token pass (Section~\ref{sec:method-training}).

\section{Experimental setup}
\label{sec:setup}

\subsection{Datasets and benchmarks}
\label{sec:setup-benchmarks}

\paragraph{Training data.} InStep reads the internal states of the model whose steps it verifies, so it has to be trained on traces written by that model. We use the training traces released by ReProbe~\citep{ni2026reprobe}. For each model it studies, ReProbe provides the step-by-step solutions that this model generated for the problems of PRM800K~\citep{lightman2023verify}, a dataset of solutions to MATH problems in which every step carries a human correctness label. For Qwen3-8B, these traces contain 167{,}355 labelled steps, of which 7.3\% are labelled incorrect, so incorrect steps are the minority class (Table~\ref{tab:training-data} gives the same counts for the three other models). Each step has two labels, both given by an LLM judge that sees the reference solution of the problem. The judge is DeepSeek-R1~\citep{deepseek2025r1} for the first label and Qwen3-8B itself for the second. We also train InStep on PRM800K~\citep{lightman2023verify}, on its original solutions, written by GPT-4 rather than by Qwen3-8B, and their human labels, drawing 100{,}000 labelled steps per seed from its training split (Table~\ref{tab:training-data}).

We remove from all training data the problems that also appear in ProcessBench~\citep{zheng2025processbench}, since we use it as a test set.

\paragraph{Test data.} We evaluate InStep on two benchmarks. The first is the step benchmark of ReProbe~\citep{ni2026reprobe}, on which lightweight probes are compared and which is also specific to each model. Every model is tested on traces that it wrote itself, and every step is labelled by DeepSeek-R1. The benchmark has eight test sets, three in-domain (ID: MATH~\citep{hendrycks2021math}, GSM8K~\citep{cobbe2021gsm8k}, ProofNet~\citep{azerbayev2023proofnet}) and five out-of-domain (OOD: the Trips, Meetings and Calendar tasks of NATURAL PLAN~\citep{zheng2024naturalplan}, StrategyQA~\citep{geva2021strategyqa} and ScienceQA~\citep{lu2022scienceqa}). Table~\ref{tab:test-sets} gives the size of each set and its share of incorrect steps. ReProbe released the eight test sets for the three Qwen3 models and five of them for Phi-4~\citep{abdin2024phi4}.

The second benchmark is ProcessBench~\citep{zheng2025processbench}, on which PRMs are usually compared. It contains 3{,}400 solutions to math problems (GSM8K, MATH, OlympiadBench~\citep{he2024olympiadbench}, Omni-MATH~\citep{gao2024omnimath}) in which human experts annotated the first incorrect step. These solutions were written by other models, so ProcessBench tests InStep on traces that the model did not generate itself.

For test-time use (Section~\ref{sec:results-tts}), we use the ten candidate solutions per question that ReProbe released for the eight test sets, so that every verifier ranks the same candidates. Latency grows with the length of a trace. We measure it on MATH-500~\citep{lightman2023verify}, whose traces are the longest, with 35 steps on average against at most 17 on ReProbe's sets (Appendix~\ref{app:implementation}).

\subsection{Models}
\label{sec:setup-backbones}
To ensure a fair comparison, we use the four models of the ReProbe benchmark~\citep{ni2026reprobe}, namely Qwen3-1.7B, Qwen3-8B and Qwen3-32B~\citep{yang2025qwen3}, and Phi-4~\citep{abdin2024phi4}. ReProbe reports its full set of baselines on Qwen3-8B only, so our detailed analyses (ablations, ProcessBench and test-time use) are run on that model, and Section~\ref{sec:results-backbones} reports the three others. Every model trains for one epoch except Qwen3-32B, which has about a quarter of Qwen3-8B's labelled steps and trains for four, so that it gets as many optimiser steps (2{,}040 against 1{,}966) and stable seeds (Appendix~\ref{app:hyperparameters}).

For the other models, we follow ReProbe's training sets, which are labelled by GPT-OSS-120B~\citep{openai2025gptoss} on Qwen3-1.7B and Qwen3-32B and by Qwen3-8B on Phi-4. On Qwen3-8B, we train three versions of InStep, which differ only in their labels. InStep (DS) uses the DeepSeek-R1 labels and InStep (self) the labels of Qwen3-8B, both on the Qwen3-8B traces released by ReProbe. InStep (PRM800K) is trained on PRM800K's own solutions and human labels (Section~\ref{sec:setup-benchmarks}). Throughout the paper, the parentheses after a method give its training labels.

\subsection{Baselines}
\label{sec:setup-baselines}
We compare InStep with the three lines of work of Section~\ref{sec:intro}. ReProbe~\citep{ni2026reprobe} reports nine training-free uncertainty scores and eight PRMs. Table~\ref{tab:reprobe-qwen3-8b} shows the strongest of each, and Appendix~\ref{app:additional} lists them all with their references. The third line, lightweight probes, is the one InStep belongs to, and there the comparison is between ways of representing a step. ReProbe's own probe is a small transformer trained on features saved during generation. Of its feature sets we report the one that works best, the hidden states of all layers, linearly projected and mean-pooled over the tokens of the step. We call it ReProbe throughout.

A simpler representation of a step is its last token. Our \emph{last-token probe} is adapted from STEP~\citep{liang2026step}, which reads the model's last-layer state at that token with a two-layer MLP ($d \to 512 \to 1$). STEP itself does another task. It predicts whether a trace will end in the right answer, and in training every step takes the label of its trace. We keep its input, its MLP and its hyperparameters, and train them on the same data and step labels as InStep (Appendix~\ref{app:implementation}, mean of three seeds). Like InStep it reads a single state per step, so comparing the two shows what the tokens and offsets bring.

Finally, we add three more baselines that we train or run ourselves. The first is ReProbe's probe retrained with its released hyperparameters on InStep's training set. ReProbe's released probes were trained on its traces with the problems that also appear in ProcessBench, so the retrained probe learns from exactly the same data as InStep. The second is the same probe with the tokens after the step masked (Appendix~\ref{app:reprobe-repro}), so that it reads the same text as InStep. The third, P(No), prompts Qwen3-8B to say whether the step is correct and takes the probability of the answer ``No''. The versions of InStep compared to these baselines are the three trained on Qwen3-8B (Section~\ref{sec:setup-backbones}).

\subsection{Metrics}
\label{sec:setup-metrics}

Following ReProbe~\citep{ni2026reprobe}, we report the PR-AUC of the ``incorrect'' class on each set, and ID, OOD and All
average the corresponding sets. PR-AUC looks at the incorrect class only and depends on its share, so
AUROC and F1 are given as well (Appendix~\ref{app:additional}, Table~\ref{tab:reprobe-metrics}). Baseline values are those reported by ReProbe~\citep{ni2026reprobe}, and the scores of InStep and of the baselines we train or run ourselves (Section~\ref{sec:setup-baselines}) are computed on its released test
traces and labels (Appendix~\ref{app:reprobe-repro}) as the mean of three seeds. When we say that one method leads another, the 95\% interval of a paired bootstrap over traces (over questions for answer accuracy) excludes zero, and when we call them level, it does not.

\begin{table}[t]
  \centering
  {\footnotesize
  \setlength{\tabcolsep}{5pt}
  \renewcommand{\arraystretch}{1.02}
  \fitcol{\begin{tabular}{l ccc}
\toprule
Method & ID & OOD & All \\
 & {\scriptsize\color{black!65}\begin{tabular}{@{}c@{}}MATH, GSM8K, \\ ProofNet\end{tabular}} & {\scriptsize\color{black!65}\begin{tabular}{@{}c@{}}Trips, Meet., Cal., \\ StrQA, SciQA\end{tabular}} & {\scriptsize\color{black!65}\begin{tabular}{@{}c@{}}all 8 \\ sets\end{tabular}} \\
\midrule
\multicolumn{4}{@{}l}{\footnotesize\bfseries\color{black!55}Uncertainty scores (no training)} \\
MaxProb & .174 & .418 & .326 \\
P(No), prompted$^{\ast}$ & .393 & .564 & .500 \\
\addlinespace[3pt]
\multicolumn{4}{@{}l}{\footnotesize\bfseries\color{black!55}Process reward models (separate model)} \\
Math-Shepherd-PRM-7B & .311 & .536 & .451 \\
Universal-PRM-7B & .496 & .566 & .540 \\
Qwen2.5-Math-7B-PRM800K & .500 & .594 & .559 \\
Qwen2.5-Math-PRM-7B & .514 & .595 & .565 \\
\addlinespace[3pt]
\multicolumn{4}{@{}l}{\footnotesize\bfseries\color{black!55}ReProbe (probe on stored states)} \\
ReProbe (self) & .498 & .667 & .604 \\
ReProbe (DS) & .488 & .639 & .582 \\
\addlinespace[3pt]
\multicolumn{4}{@{}l}{\footnotesize\bfseries\color{black!55}Probes trained on InStep's data (our runs)} \\
ReProbe (DS), retrained & .487 & .652 & .590 \\
Last-token probe (DS) & .479 & .661 & .593 \\
\midrule
\multicolumn{4}{@{}l}{\footnotesize\bfseries\color{black!55}Ours} \\
\rowcolor{oursrow}\textbf{InStep} (self) & \textbf{.584} & \textbf{.693} & \textbf{.652} \\
\rowcolor{oursrow}\textbf{InStep} (DS) & \underline{.573} & \underline{.692} & \underline{.647} \\
\bottomrule
\end{tabular}
}\par}
  \caption{PR-AUC ($\uparrow$) of incorrect-step detection on the ReProbe benchmark (Qwen3-8B), averaged over
    the three in-domain (ID) math sets, the five out-of-domain (OOD) planning and QA sets, and all
    eight (per set in Table~\ref{tab:reprobe-qwen3-8b-sets}). Printed rows are from ReProbe. Our runs:
    the two probes trained on InStep's data and $^{\ast}$a prompted P(No)
    (Section~\ref{sec:setup-baselines}). Last-token probe: adapted from STEP~\citep{liang2026step}. Self, DS: label source. The other scores and PRMs printed by ReProbe are in Table~\ref{tab:reprobe-qwen3-8b-sets}, and AUROC and F1 of the rows we score in Table~\ref{tab:reprobe-metrics}.
    \textbf{Bold}: best; \underline{underlined}: second.}
  \label{tab:reprobe-qwen3-8b}
\end{table}

\section{Results}
\label{sec:results}
We first compare InStep with the other probes on ReProbe's benchmark, then look for the part of it that explains the result. From there we move to ProcessBench to measure it against PRMs, and end with test-time use and cost.

\subsection{ReProbe benchmark}
\label{sec:results-reprobe}

On Qwen3-8B (Table~\ref{tab:reprobe-qwen3-8b}), both label sources put InStep ahead of every other row, by at least 0.043 overall PR-AUC over the best
printed ReProbe probe and 0.082 over the best PRM. With DeepSeek-R1 labels it is the best method on four of the eight
sets and with self labels on three others; only ScienceQA goes to ReProbe (Table~\ref{tab:reprobe-qwen3-8b-sets}). Every row of Table~\ref{tab:reprobe-qwen3-8b} is higher on OOD than on ID because PR-AUC rises with the share of incorrect steps, 38\% on average on the OOD sets against 12\% on ID (Table~\ref{tab:test-sets}). In AUROC, which does not depend on that share, every method we score is higher on ID (Table~\ref{tab:reprobe-metrics}). InStep (DS) also drops out of domain, from 0.883 to 0.830, but still leads the other methods on both groups. It leads in F1 too, with 0.616 against 0.558 for ReProbe (DS) and 0.539 for the best PRM.

The printed ReProbe rows were trained by ReProbe with its own training and validation split. InStep uses the same traces without the ProcessBench problems, so the fairest
comparison is with the probes we retrained on exactly InStep's training set. These probes learn from the same data as InStep and differ in how they represent a step. Pooling the step (ReProbe's head, retrained) and reading its last token (the last-token probe) end level with each other, 0.057 and 0.054 below InStep's tokens and offsets. The prompted P(No) is the best of the training-free scores, still 0.147 below InStep. \label{sec:analysis-lora}Even training the model's own weights does not do better. Qwen3-8B fine-tuned as a rank-16 LoRA classifier~\citep{hu2022lora}, an intrusive method, ends level with InStep (0.651) with 50 times its trained parameters (Appendix~\ref{app:hyperparameters}).

\begin{figure}[!htb]
  \centering
  \fitcol{\newcommand{\fesbar}[3]{\draw[draw=black, fill=#3, line width=0.4pt] (#1-0.125,0) rectangle (#1+0.125,#2-60);
  \node[font=\fontsize{7}{8}\selectfont, anchor=south, inner sep=1pt] at (#1,#2-60) {\pgfmathprintnumber[fixed,fixed zerofill,precision=1]{#2}};}
\newcommand{\fesbox}[2]{\node[draw=black, fill=#2, line width=0.5pt, minimum width=3.3mm, minimum height=2.5mm, inner sep=0pt] at (#1) {};}
\newcommand{\feserr}[1]{\node[draw=black, fill=errfill, line width=0.5pt, minimum width=3.3mm, minimum height=2.5mm, inner sep=0pt, font=\scriptsize, text=errcol] at (#1) {$\times$};}
\begin{tikzpicture}[x=17.0mm, y=0.5mm]
\draw[line width=0.7pt] (-0.5,0) -- (2.5,0);
\draw[line width=0.7pt] (-0.5,0) -- (-0.5,28);
\foreach \v in {60,70,80} {\draw[line width=0.7pt] (-0.5,\v-60) -- ++(-2.5pt,0) node[left, font=\footnotesize, inner sep=2pt] {\v};}
\node[rotate=90, font=\footnotesize] at (-0.89,14) {AUROC ($\times$100)};
\fesbar{-0.31}{84.7}{instepdark}
\fesbar{0}{80.8}{rpcol}
\fesbar{0.31}{84.1}{prmcol}
\fesbox{-0.20,-4.6}{white}
\fesbox{0.00,-4.6}{white}
\feserr{0.20,-4.6}
\node[font=\footnotesize, anchor=north, inner sep=1pt, align=center] at (0,-7.8) {up to\\[-2pt]first error};
\fesbar{0.69}{70.8}{instepdark}
\fesbar{1}{64.9}{rpcol}
\fesbar{1.31}{66.7}{prmcol}
\feserr{0.80,-4.6}
\fesbox{1.00,-4.6}{white}
\feserr{1.20,-4.6}
\node[font=\footnotesize, anchor=north, inner sep=1pt, align=center] at (1,-7.8) {after\\[-2pt]first error};
\fesbar{1.69}{85.0}{instepdark}
\fesbar{2}{81.4}{rpcol}
\fesbar{2.31}{77.8}{prmcol}
\fesbox{1.60,-4.6}{white}
\fesbox{1.80,-4.6}{white}
\feserr{2.00,-4.6}
\fesbox{2.20,-4.6}{white}
\feserr{2.40,-4.6}
\node[font=\footnotesize, anchor=north, inner sep=1pt, align=center] at (2,-7.8) {all\\[-2pt]steps};
\draw[draw=black, fill=instepdark, line width=0.4pt] (2.56,21) rectangle ++(0.08,3.4); \node[font=\scriptsize, anchor=west, inner sep=1.5pt] at (2.64,22.7) {\textbf{InStep}};
\draw[draw=black, fill=rpcol, line width=0.4pt] (2.56,14) rectangle ++(0.08,3.4); \node[font=\scriptsize, anchor=west, inner sep=1.5pt] at (2.64,15.7) {ReProbe};
\draw[draw=black, fill=prmcol, line width=0.4pt] (2.56,7) rectangle ++(0.08,3.4); \node[font=\scriptsize, anchor=west, inner sep=1.5pt] at (2.64,8.7) {PRM-7B};
\end{tikzpicture}}
  \caption{Step classification on Qwen3-8B before and after the first error (mean of the eight test sets,
    DeepSeek-R1 labels), with each trace split at its first step labelled incorrect. We report AUROC
    here because incorrect steps are 13\% of the steps up to the first error and 63\% of those after
    it, and PR-AUC cannot be compared across such different rates. InStep and ReProbe~\citep{ni2026reprobe}
    are the best version of each in Table~\ref{tab:reprobe-qwen3-8b} (self labels), and PRM-7B is Qwen2.5-Math-PRM-7B~\citep{zhang2025lessons}.
    The axis starts at 60.}
  \label{fig:first-error-split}
\end{figure}
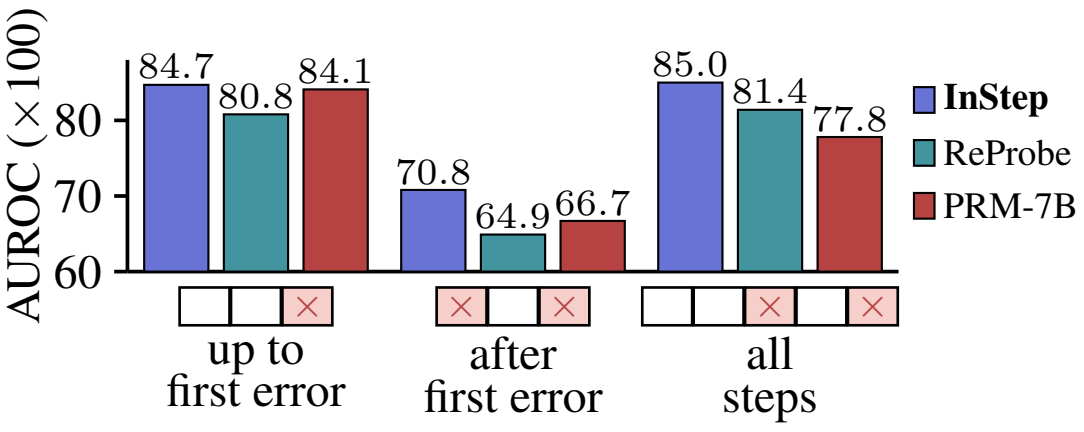

The lead over the PRMs comes from the steps after the first error
(Figure~\ref{fig:first-error-split}), which make up 81.5\% of the incorrect steps (61\% to 89\%
per set) and which PRMs are usually not trained to judge (Section~\ref{sec:related}). Up to and including the first
error, as DeepSeek-R1 labels it, InStep and Qwen2.5-Math-PRM-7B are level, and both lead ReProbe's best probe by 0.03 to 0.04 AUROC. After the first error, where correct and
incorrect steps still have to be told apart, InStep leads both, by 0.04 and 0.06.
Table~\ref{tab:first-error} gives each set, and Figure~\ref{fig:example} gives an example of a proof step by step.

\subsection{Ablations}
\label{sec:analysis-ablations}
InStep leads the other probes, and we now remove its parts one at a time to see which one explains it (Table~\ref{tab:ablation}). We do so on Qwen3-8B with DeepSeek-R1 labels, which are level with the self labels ($-0.005$ [$-0.011$, $+0.003$]) and are those on which we chose the learning rate and retrained the other probes. The step token's per-layer offsets carry the method. Without them, InStep loses 0.027 PR-AUC on ReProbe's benchmark, while the marker's offsets are worth 0.008. With no offsets at all, the marker and the chained step tokens no longer help, and the tokens even end 0.015 below the embedding-only design of
ScratchProbe~\citep{seifi2026scratchprobe}, at the learning rate where both train stably (Appendix~\ref{app:hyperparameters}). The offsets count most in the middle of the network, just below the layers where the signal becomes readable (Appendix~\ref{app:additional}, Figure~\ref{fig:signal-depth}).

\begin{table}[!htb]
  \centering
  {\footnotesize
  \setlength{\tabcolsep}{4pt}
  \renewcommand{\arraystretch}{0.95}
  \fitcol{\begin{tabular}{l r c}
\toprule
Variant & Params & PR-AUC$\uparrow$ \\
\midrule
\rowcolor{oursrow}InStep & 307K & \textbf{.647} \\
\quad without chained step tokens & 307K & \cellcolor{red!12}.643 \\
\quad without the step-start marker & 156K & \cellcolor{red!12}\underline{.644} \\
\quad without both (offsets only) & 156K & \cellcolor{red!12}.643 \\
\quad without the marker's offsets & 160K & \cellcolor{red!15}.639 \\
\quad without the step token's offsets & 160K & \cellcolor{red!26}.620 \\
\quad without offsets & 12K & \cellcolor{red!45}.585 \\
\quad without all three (embedding only) & 8.2K & \cellcolor{red!37}.600 \\
\bottomrule
\end{tabular}
}\par}
  \caption{Ablations on Qwen3-8B with DeepSeek-R1 labels: InStep and InStep with parts removed. Params: parameters added to Qwen3-8B. Overall
    PR-AUC on ReProbe's benchmark, mean of three seeds; the shading darkens with the drop from InStep.}
  \label{tab:ablation}
\end{table}

The chained step tokens and the step-start marker complete the design. On Qwen3-8B, where we chose them, each adds 0.003 to 0.004, and we kept them fixed on the other models. Their gain is largest on Qwen3-32B (0.015 for the chained step tokens and 0.021 for the marker, Table~\ref{tab:ablation-models}). The full design is the only setting that stays at or near the best on all four models without retuning.

\subsection{Generalisation to other models}
\label{sec:results-backbones}

The results so far come from one model. For each of the three others of the benchmark, InStep is trained and tested on the traces written by that model, and the picture does not change (overall PR-AUC, Appendix~\ref{app:additional}, Table~\ref{tab:reprobe-backbones}).
InStep is the best method on each of them, by 0.058 on Qwen3-1.7B, 0.051 on Qwen3-32B and 0.036 on Phi-4 over the best other row, and across the three Qwen3 models the gap to ReProbe stays near 0.05 from 1.7B to 32B parameters (Table~\ref{tab:size}). In F1, it ends slightly below the best other method on Qwen3-1.7B and Phi-4 (Appendix~\ref{app:additional}).

\subsection{ProcessBench}
\label{sec:results-processbench}
We now measure InStep against PRMs, on the benchmark where they are usually evaluated. ProcessBench asks a verifier to find the first incorrect step of a solution, or to say that there is none. Its first errors were marked by people, where ReProbe's benchmark is labelled by an LLM judge on the model's own traces. Its solutions were written by other models, so Qwen3-8B encodes each one as if it were its own reply, and InStep scores it with the offline pass of Section~\ref{sec:method-use}. Since
a step is judged from what precedes it, the scores given here are those InStep would give while the
solution is being written. The positives are the first incorrect steps, and the negatives are the steps before them and every step of a fully correct solution. We rank them without a threshold (AUROC, PR-AUC), then compute ProcessBench's F1, which needs one. InStep has no default threshold, so we set it on 20 labelled solutions per subset. Published F1 scores fix the threshold without any test labels, so they cannot be compared with ours (Appendix~\ref{app:processbench}).

\begin{table}[!htb]
  \centering
  {\footnotesize
  \setlength{\tabcolsep}{2.8pt}
  \renewcommand{\arraystretch}{0.95}
  \fitcol{\begin{tabular}{l ccc}
\toprule
 & \multicolumn{2}{c}{No threshold} & Threshold \\
\cmidrule(lr){2-3} \cmidrule(lr){4-4}
Method & AUROC$\uparrow$ & PR-AUC$\uparrow$ & F1$\uparrow$ \\
\midrule
\multicolumn{4}{@{}l}{\footnotesize\bfseries\color{black!55}Uncertainty scores} \\
MaxProb & .718 & .294 & .236 \\
P(No), prompted$^{\ast}$ & .894 & .605 & .548 \\
\addlinespace[3pt]
\multicolumn{4}{@{}l}{\footnotesize\bfseries\color{black!55}Process reward models} \\
Qwen2.5-Math-7B-PRM800K & .919 & .689 & .586 \\
Qwen2.5-Math-PRM-7B & \textbf{.955} & \textbf{.817} & \textbf{.698} \\
\addlinespace[3pt]
\multicolumn{4}{@{}l}{\footnotesize\bfseries\color{black!55}ReProbe} \\
ReProbe (self) & .891 & .607 & .541 \\
ReProbe (DS) & .911 & .662 & .570 \\
\addlinespace[3pt]
\multicolumn{4}{@{}l}{\footnotesize\bfseries\color{black!55}Probes trained on InStep's data} \\
Last-token probe (PRM800K) & .771 & .409 & .359 \\
ReProbe, masked (PRM800K) & .897 & .615 & .506 \\
\midrule
\multicolumn{4}{@{}l}{\footnotesize\bfseries\color{black!55}Ours} \\
\rowcolor{oursrow}\textbf{InStep} (self) & .930 & .727 & .630 \\
\rowcolor{oursrow}\textbf{InStep} (DS) & .935 & .741 & .632 \\
\rowcolor{oursrow}\textbf{InStep} (PRM800K) & \underline{.949} & \underline{.782} & \underline{.661} \\
\bottomrule
\end{tabular}
}\par}
  \caption{First-error detection on ProcessBench, with Qwen3-8B encoding every solution (mean of the four
    subsets, per subset in Table~\ref{tab:processbench-sets}). AUROC and PR-AUC use no threshold, and F1 uses a threshold
    set on 20 labelled solutions per subset (Appendix~\ref{app:processbench}). In parentheses: the training labels. Masked: the probe sees
    the trace up to the end of the step only. $^{\ast}$Zero-shot prompt.}
  \label{tab:processbench}
\end{table}

Trained on PRM800K's human labels, InStep comes within 0.006 AUROC of Qwen2.5-Math-PRM-7B (Table~\ref{tab:processbench}) and is 0.030 ahead of
Qwen2.5-Math-7B-PRM800K, a 7B PRM trained on the same labels,
without fine-tuning any weight of Qwen3-8B. This is close to having a PRM built into the model, since InStep flags a step from the model's own states almost as well as a dedicated 7B verifier. The gap to
the stronger PRM is wider in PR-AUC (0.035) and in F1 (0.037), where the threshold is set on a few
labelled solutions.

Reading a dedicated token pays most here, since the other lightweight probes, which read the states computed for generation, do not hold up on human first-error labels. On the same model, data and PRM800K labels as InStep, ReProbe's masked head ends 0.052 below InStep and the last-token probe 0.178 below (0.085 when both are trained on DeepSeek-R1 labels, Appendix~\ref{app:processbench}). ReProbe's released probes, trained by ReProbe on its own data, end 0.038 (DS) and 0.058 (self) below InStep, and below the PRM trained on PRM800K as well. The effect of the label source is given in Appendix~\ref{app:additional}.

\subsection{Test-time use}
\label{sec:results-tts}
It remains to see what these scores are worth downstream. At test time they can rank candidate solutions and set aside the least trusted traces, a trace being scored by its worst step. In best-of-$N$~\citep{snell2024scaling}, the verifier picks one of $N$ solutions, and in beam search it chooses at every step which partial solutions go on. In both, InStep is level with Qwen2.5-Math-PRM-7B and with ReProbe's probes, for 51\,ms of verifier time per question against 299\,ms for the PRM, and none of them clearly beats majority vote~\citep{wang2023selfconsistency} (Appendix~\ref{app:tts}).

\label{sec:results-abstention}

\paragraph{Abstention.} When only the lowest-scoring traces are kept, InStep has the lowest area under the risk-coverage curve over the eight test sets pooled, 0.172 against 0.181 for ReProbe's probes and 0.192 for Qwen2.5-Math-PRM-7B, with either label source\ (curves in Appendix~\ref{app:additional}, Figure~\ref{fig:abstention}).

\subsection{Quality against cost}
\label{sec:results-cost}
\begin{figure}[!htb]
  \centering
  \begin{tikzpicture}[baseline=(current bounding box.south)]
\begin{axis}[
  width=0.6\linewidth, height=3.4cm,
  xmode=log, xmin=1e5, xmax=3e10, ymin=0.30, ymax=0.76, xminorticks=false,
  xtick={1e5,1e7,1e9}, xticklabels={100K,10M,1B},
  ytick={0.3,0.4,0.5,0.6,0.7},
  yticklabel style={/pgf/number format/fixed, /pgf/number format/precision=1},
  tick label style={font=\footnotesize},
  xlabel={\textbf{(a)} PR-AUC against\\added parameters},
  xlabel style={font=\footnotesize, align=center, yshift=3pt},
  clip=false,
]
\addplot[only marks, mark=triangle*, mark size=2.4pt, mark options={draw=black, fill=neutral, line width=0.4pt}] coordinates {(1.5e+09,0.371) (1.5e+09,0.344) (7.2e+09,0.451) (8e+09,0.442) (8e+09,0.404) (7.6e+09,0.540) (7.6e+09,0.559) (7.6e+09,0.565)};
\addplot[only marks, mark=diamond*, mark size=3.0pt, mark options={draw=black, fill=rpcol, line width=0.4pt}] coordinates {(8.14e+06,0.604)};
\addplot[only marks, mark=square*, mark size=2.2pt, mark options={draw=black, fill=neutraldark, line width=0.4pt}] coordinates {(2.098e+06,0.593)};
\addplot[only marks, mark=*, mark size=3.0pt, mark options={draw=black, fill=instepdark, line width=0.4pt}] coordinates {(3.072e+05,0.652)};
\node[font=\footnotesize, text=instepdark, anchor=south west, inner sep=3pt] at (axis cs:1.5e+05,0.665) {\textbf{InStep}};
\node[font=\footnotesize, align=center, anchor=north, inner sep=4pt, xshift=-1mm] at (axis cs:2.098e+06,0.593) {Last\\[-3pt]token};
\node[font=\footnotesize, anchor=north west, inner sep=2pt] at (axis cs:1.0e+07,0.60) {ReProbe};
\node[font=\footnotesize, anchor=east, inner sep=5pt] at (axis cs:1.5e+09,0.36) {PRMs};
\end{axis}
\end{tikzpicture}%
\hfill%
\begin{tikzpicture}[baseline=(current bounding box.south)]
\begin{axis}[
  width=0.44\linewidth, height=3.4cm,
  xbar=1pt, bar width=6pt, xmin=0, xmax=68,
  xtick={0,20,40},
  symbolic y coords={InStep,ReProbe,PRM}, ytick=data,
  yticklabels={\textbf{InStep},ReProbe,PRM-7B},
  enlarge y limits=0.25,
  tick label style={font=\footnotesize},
  nodes near coords, nodes near coords style={font=\scriptsize, inner sep=1.5pt, /pgf/number format/fixed,
    /pgf/number format/fixed zerofill, /pgf/number format/precision=1},
  xlabel={\textbf{(b)} Latency (ms)\\{\scriptsize\fboxsep=0pt\fbox{\color{neutraldark}\rule{2.2mm}{1.7mm}}\,1\ \ \fbox{\color{neutral}\rule{2.2mm}{1.7mm}}\,10 per call}},
  xlabel style={font=\footnotesize, align=center, yshift=3pt, xshift=-4mm},
]
\addplot[fill=neutral, draw=black, line width=0.5pt] coordinates {(5.14,InStep) (14.04,ReProbe) (44.35,PRM)};
\addplot[fill=neutraldark, draw=black, line width=0.5pt] coordinates {(9.77,InStep) (9.38,ReProbe) (29.88,PRM)};
\end{axis}
\end{tikzpicture}
  \caption{InStep against the other step verifiers on Qwen3-8B. (a)~Overall PR-AUC on the ReProbe
    benchmark against added parameters (log scale). (b)~Mean time to score a finished MATH-500 trace (offline) on an H100, with one trace per call or the ten candidates of a question in one call.}
  \label{fig:reprobe-cost}
\end{figure}
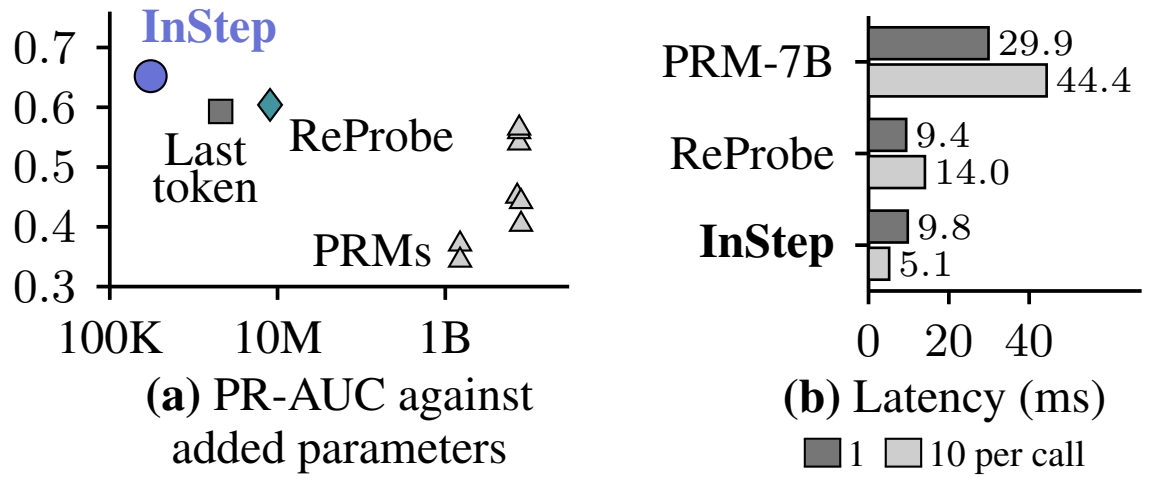

InStep adds 0.31M parameters, where the last-token probe adds 2.1M, the ReProbe head 8.1M
and a PRM 1.5B to 8B (Figure~\ref{fig:reprobe-cost}a), and no other non-intrusive method reaches its PR-AUC at any
size; the closest, ReProbe, adds 26 times more.

InStep is also fast (Figure~\ref{fig:reprobe-cost}b, Appendix~\ref{app:implementation}). Offline, it scores a whole trace in 9.8\,ms on average, close to the ReProbe head and three times faster than Qwen2.5-Math-PRM-7B. Online, it adds less than 0.2\% to the time the model takes to write the trace. At their fastest, InStep is nearly twice as fast as ReProbe and about six times as fast as the PRM.

\section{Conclusion}
\label{sec:conclusion}

We set out to check reasoning steps with nothing but the model that writes them. Kept frozen, that
model can do it through two trained tokens per step that carry per-layer offsets, without changing what it writes. In our ablations, most of the gain comes from
the per-layer offsets, and a trained embedding alone is not enough. With 0.31M
parameters, InStep is the best method on all four models of the ReProbe benchmark and nearly matches the
strongest 7B PRM on ProcessBench. At test time it selects answers as well as that PRM
for about a sixth of the verifier time. InStep points to the suspicious steps of a trace but does not
yet turn them into better answers. We leave acting on a flagged step during generation
to future work.

\section*{Limitations}
\label{sec:limitations}
\paragraph{Where the lead comes from.} InStep's lead over Qwen2.5-Math-PRM-7B on ReProbe's benchmark
comes from the steps after the first error (Section~\ref{sec:results-reprobe}). Up to
and including the first error the two are level, and on ProcessBench's human first-error labels the
PRM stays ahead (Section~\ref{sec:results-processbench}).

\paragraph{Threshold.} InStep has no operating point that can be deployed as is. A PRM is commonly used at a
threshold of 0.5, whereas InStep is trained at the natural share of incorrect steps
(7.3\% on Qwen3-8B) and its scores come with no such default, so a threshold has to be set on a few
labelled solutions. At 0.5, its ProcessBench F1 falls well below that of Qwen2.5-Math-PRM-7B (Appendix~\ref{app:processbench}).

\paragraph{Answers.} Better step scores did not turn into better answers. In best-of-$N$ and beam
search InStep is level with a 7B PRM and with ReProbe
(Section~\ref{sec:results-tts}). Our beam search also runs below the one ReProbe reports, which its
release does not let us reproduce, so the test-time comparison holds within our harness only.

\paragraph{Training.} InStep needs step labels, and the best label source depends on the evaluation. PRM800K's human labels give the best ProcessBench scores and labels on the model's own traces the best scores on ReProbe's benchmark (Appendix~\ref{app:additional}). Training can also be fragile at scale. On Qwen3-32B one epoch was unstable, and it took four to get stable seeds (Appendix~\ref{app:hyperparameters}).

\paragraph{Scope.} InStep needs the model's weights and cache, so it cannot be used on models behind
an API, and each model needs its own trained InStep parameters. We tested two model families up to 32B
parameters, on English math, planning and question answering, with steps cut at line breaks or
sentences, and the labels of ReProbe's benchmark come from an LLM judge (DeepSeek-R1), not from people.

\section*{Ethical considerations}
Our experiments use public datasets of math, planning and general-knowledge questions, and traces written by language models. We collected no personal data and ran no human annotation, since our step labels come from the human annotations already released with PRM800K and ProcessBench or from LLM judges. All the models and datasets we use are publicly available, and Appendix~\ref{app:implementation} gives their licences. InStep is meant to help people find faulty steps. It misses some of them, so a trace that it passes should not be taken as correct where a mistake has consequences.

\bibliography{references}

\appendix
\section{Implementation details}
\label{app:implementation}
\paragraph{Inputs.} Every trace is read in the format its model wrote it, so that the text states
are the generation states. On Qwen3-8B, Qwen3-32B and Phi-4 this is ReProbe's sampling prompt in the
model's chat template, without thinking, followed by the reply, one step per line (``- Step $k$:'',
the final answer line included); the step token takes the position after the step's line break. Our
port of ReProbe's step splitter gives as many steps as labels on all eight test sets. Qwen3-1.7B
writes in native thinking, where the reply is cut at 1{,}024 tokens and a step is a sentence. ReProbe's
sentence splitter re-spaces the text, so we locate each labelled sentence by its token ids and widen
it to token boundaries. InStep (PRM800K) trains on PRM800K's solutions in Qwen3-8B's chat template,
steps separated by a blank line, and reads the test sets and ProcessBench in ReProbe's format without
retraining.

\begin{table}[tb]
  \centering
  {\footnotesize
  \setlength{\tabcolsep}{3pt}
  \fitcol{\begin{tabular}{ll rrr rrr}
    \toprule
    & & \multicolumn{3}{c}{Training split} & & & \\
    \cmidrule(lr){3-5}
    Model & Labels & Traces & Steps & \%\,inc. & Ep. & Opt.\ st. & Cap \\
    \midrule
    Qwen3-8B   & DS & 28{,}725 & 167{,}355 & 7.3 & 1 & 1{,}966 & 88 \\
    Qwen3-8B   & self          & 27{,}991 & 162{,}537 & 7.3 & 1 & 1{,}906 & 88 \\
    Qwen3-8B   & PRM800K       & \multicolumn{1}{c}{--} & 94{,}186 & \multicolumn{1}{c}{--} & 1 & 1{,}769 & 56 \\
    Qwen3-1.7B & GPT-OSS & 9{,}577  & 397{,}474 & 3.5 & 1 & 9{,}576 & 29 \\
    Qwen3-32B  & GPT-OSS & 9{,}554  & 44{,}110  & 7.6 & 4 & 2{,}040 & 89 \\
    Phi-4      & Qwen3-8B      & 28{,}728 & 184{,}734 & 5.9 & 1 & 2{,}282 & 84 \\
    \bottomrule
  \end{tabular}}\par}
  \caption{Training data and budget of InStep per model. Steps: labelled steps (all steps of
    every trace, including those after the first error); \% inc.: share labelled incorrect.
    Qwen3-1.7B's steps are sentences of its thinking text. Ep.: epochs; Opt.\ st.: optimiser steps over all epochs. A batch holds whole traces, at most 16{,}000 padded text tokens and at most Cap labelled steps; a trace with more steps than the cap is never cut and forms a batch of its own. DS: DeepSeek-R1; GPT-OSS: GPT-OSS-120B. PRM800K: 100{,}000 steps drawn per
    seed from PRM800K's training split (human labels), about 94{,}200 once ProcessBench problems are removed; the three seeds give 1{,}762 to 1{,}771 optimiser steps.}
  \label{tab:training-data}
\end{table}

\begin{table}[tb]
  \centering
  {\footnotesize
  \fitcol{\begin{tabular}{l rrr}
    \toprule
    Set & Traces & Steps & \%\,incorrect \\
    \midrule
    MATH       & 728 & 6{,}164 & 16.1 \\
    GSM8K      & 200 & 1{,}106 & 8.6 \\
    ProofNet   & 186 & 1{,}640 & 10.3 \\
    Trips      & 318 & 5{,}492 & 53.1 \\
    Meetings   & 200 & 2{,}569 & 59.1 \\
    Calendar   & 200 & 1{,}616 & 47.5 \\
    StrategyQA & 500 & 2{,}865 & 18.9 \\
    ScienceQA  & 500 & 2{,}621 & 11.3 \\
    \midrule
    All        & 2{,}832 & 24{,}073 & \\
    \bottomrule
  \end{tabular}}\par}
  \caption{ReProbe's test sets on Qwen3-8B: traces, labelled steps and share of steps labelled
    incorrect by DeepSeek-R1.}
  \label{tab:test-sets}
\end{table}

\paragraph{Training.} The model runs in bf16 (PyTorch 2.14, Transformers 5.22) and the trained
parameters are kept in fp32. $e_s$ starts as the embedding of `` correct'', $e_m$ as that of
`` step'', the offsets at zero and the head at PyTorch's default. Traces are sorted by length and
packed into batches of at most 16{,}000 padded text tokens and a capped number of labelled steps
(Table~\ref{tab:training-data}), in an order set by the seed. One token
trains on one H100 in 12\,min on Qwen3-8B, 15\,min on Qwen3-1.7B, 23\,min on Phi-4 and 58\,min on
Qwen3-32B (four epochs).

\paragraph{Compute.} All runs used NVIDIA H100 GPUs.

\paragraph{Exactness of the two passes.} This two-pass scheme is exact and not an approximation. A single forward pass over the text with the trained tokens inserted at their positions, under the same attention mask, gives the same step-token states, and we verify this equivalence before every training run.

\paragraph{Baselines we score.} The two Qwen PRMs score each step in their own input format, and
P(incorrect) is one minus the step reward. They run under Transformers~4, because under Transformers~5 their
remote code loads without a warning and returns wrong scores. Our PRM scores match the PRM scores
stored in ReProbe's release on all 34 stored cells, and our MaxProb, MaxEntropy and Perplexity match
the stored ones on all 72. The prompted P(No) asks Qwen3-8B, in its chat format without thinking, ``Is the
current step correct? Answer Yes or No.'' after the question, the earlier steps and the step, and
takes P(No) renormalised over \{Yes, No\}; it is our own prompt, not LM-Polygraph's P(True), which
ReProbe's tables print (0.302 on Qwen3-8B, against 0.500 for this prompt). The last-token probe keeps STEP's published recipe~\citep{liang2026step}, with a weighted binary cross-entropy, Adam at $10^{-4}$ with weight decay $10^{-5}$, batch 128, and at most 20 epochs with early stopping on the validation loss.

\begin{figure}[!htb]
  \centering
  \begin{tikzpicture}
\begin{axis}[width=0.95\linewidth, height=3.6cm, tick label style={font=\footnotesize}, label style={font=\small},
  xmode=log, xmin=10, xmax=1000, ymin=49, ymax=58, clip=false,
  xtick={30,100,300,1000}, xticklabels={30,100,300,1000},
  xlabel={Verifier time per question (ms)}, ylabel={Accuracy (\%)},
]
\addplot[only marks, mark=*, mark size=2.6pt, mark options={draw=black, fill=prmcol, line width=0.4pt}] coordinates {(298.8,55.34)};
\node[font=\footnotesize, text=prmcol, anchor=south, inner sep=3pt] at (axis cs:298.8,55.34) {PRM-7B (55.3)};
\addplot[only marks, mark=*, mark size=2.6pt, mark options={draw=black, fill=rpcol, line width=0.4pt}] coordinates {(93.8,55.12)};
\node[font=\footnotesize, text=rpcol, anchor=north west, inner sep=3pt] at (axis cs:80.0,55.00) {ReProbe (55.1)};
\addplot[only marks, mark=*, mark size=2.6pt, mark options={draw=black, fill=instepdark, line width=0.4pt}] coordinates {(51.4,55.32)};
\node[font=\footnotesize, text=instepdark, anchor=south east, inner sep=3pt] at (axis cs:70.0,55.32) {\textbf{InStep} (55.3)};
\addplot[neutraldark, densely dashed, line width=0.9pt, domain=10:1000, samples=2] {50.92};
\node[font=\footnotesize, neutraldark, anchor=south east, inner sep=2pt] at (axis cs:950,50.92) {one candidate, no verifier (50.9)};
\end{axis}
\end{tikzpicture}
  \caption{Best-of-$N$ on Qwen3-8B at $N = 10$, ReProbe's released pools, mean of the eight sets.
    Accuracy against the verifier's time per question (log scale; $N$ times each verifier's best
    per-candidate latency, Section~\ref{sec:results-cost}). Dashed: one candidate, no verifier.}
  \label{fig:tts}
\end{figure}
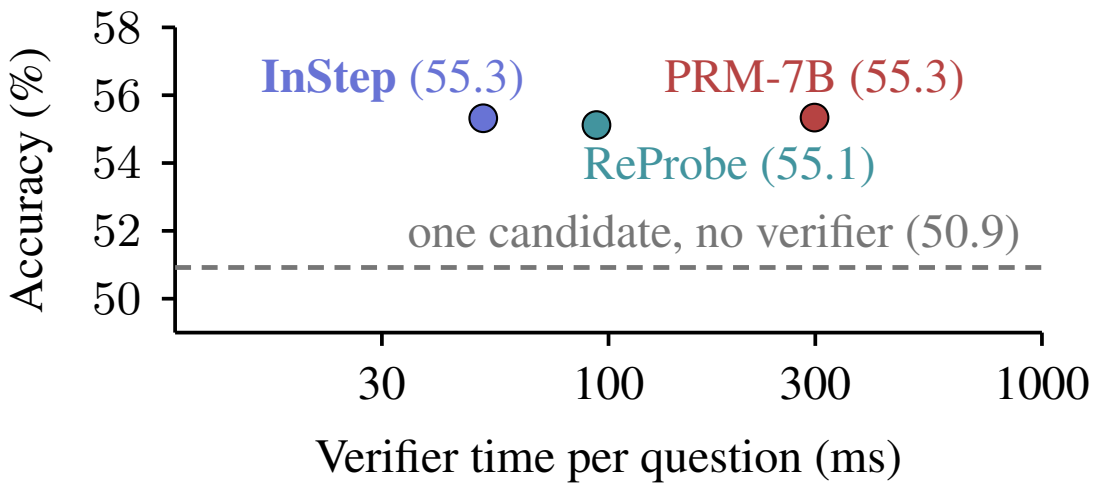

\paragraph{Latency.}
Latency is measured on 200 MATH-500
traces (ten candidates for each of 20 problems) on one H100, with one or ten traces per call. It is the time a verifier adds once
the model has written the trace and its states and cache are at hand, as they are during generation.
Reading a trace that the model did not just write costs one more forward pass of the model. Online, InStep rides on the decode step that ends each step and adds 0.27\,ms to it, against 8.7\,ms for a decode step alone, so over the 35 steps and 821 tokens of an average trace it adds less than 0.2\% to the time taken to write it. When the ten candidates of a question are scored in one call, InStep falls to 5.1\,ms per trace, since its pass runs only over the trained tokens and the fixed cost of a call is shared. Batching does not help the other two, because a batch pads every candidate to the longest one, and ReProbe and the PRM get slower. Each at its faster setting, InStep is nearly twice as fast as ReProbe and about six times as fast as the PRM. In best-of-$N$ this comes to 51\,ms of verifier time per question with InStep, 94\,ms with ReProbe and 299\,ms with Qwen2.5-Math-PRM-7B (Figure~\ref{fig:tts}).

\paragraph{Latency reader.} InStep's timings come from a reader that keeps a static copy of the
cache, which takes 1.79\,GiB of memory with one trace and 7.58\,GiB with ten on top of the
model's own peak; without it InStep adds 0.19 to 1.89\,GiB and reads in 29.0 and 8.2\,ms.

\paragraph{Licences.} The Qwen3 models and GPT-OSS-120B are under Apache 2.0, Phi-4 and DeepSeek-R1 under MIT, and the two Qwen2.5-Math PRMs under the Qwen licence. Among the datasets, PRM800K, GSM8K, MATH, ProofNet, StrategyQA and OlympiadBench are under MIT, and ProcessBench, NATURAL PLAN and Omni-MATH under Apache 2.0. ScienceQA is under CC BY-NC-SA 4.0. ReProbe's authors released their code, probes and data publicly for reproducibility, without a stated licence. We use all of these for research only. All the test data are in English.

\section{Hyperparameters and seeds}
\label{app:hyperparameters}
\paragraph{One recipe.} Every InStep token uses the recipe of Section~\ref{sec:method-training}:
AdamW without weight decay, OneCycle with a peak learning rate of $3\times10^{-3}$ and 5\% warm-up,
clipping at 1.0, one epoch (four on Qwen3-32B). We chose the learning rate and warm-up on
Qwen3-8B's validation split only: peak learning rates $\{0.5, 1, 1.5, 2, 3\}\times10^{-3}$
times warm-ups $\{5\%, 20\%\}$, three seeds each, scored by validation PR-AUC with DeepSeek-R1 labels
and by validation AUROC with PRM800K labels. A frozen rule picked $3\times10^{-3}$ with 20\% warm-up
for DeepSeek-R1 labels (0.603) and $1.5\times10^{-3}$ with 5\% for PRM800K (0.887). On Qwen3-8B, two and three epochs end level with one on the test sets (0.650 and 0.646 against 0.647, $+0.002$ [$-0.005$, $+0.008$] and $-0.001$ [$-0.013$, $+0.008$]). We kept one
recipe for every label source instead, since $3\times10^{-3}$ with 5\% warm-up is stable in all six runs,
0.006 below the first pick (0.597) and 0.002 above the second (0.889).

\paragraph{Stability.} A run is unstable if its loss becomes non-finite, if its running training loss
at any logged step after the first quarter of training is above the loss of a constant predictor, or
if its validation score is more than 0.05 below the median of the other seeds of its configuration.
A configuration is stable when its three seeds are. The rule was fixed before the sweep.

\paragraph{Ablation rows.} Each row of Table~\ref{tab:ablation} is the mean of three seeds. The rows
below InStep get their own peak learning rate from the same sweep (5\% warm-up) and rule:
$5\times10^{-4}$ for the embedding-only token and for InStep without offsets, $3\times10^{-3}$ without
both and without chained step tokens, $2\times10^{-3}$ without the marker. The two rows that remove the
offsets of one token are trained at InStep's rate. Without offsets, the token trained at InStep's rate reaches 0.602 PR-AUC, but none of its three seeds is stable, and at $5\times10^{-4}$, where it is stable, it ends 0.015 below the embedding-only token ($[+0.004, +0.026]$).

Two variants outside the table did not help either. Letting a step token see every earlier marker, and not only its own, gives 0.640, and swapping the offsets for as many parameters in key and value slots at every layer gives 0.599.

\begin{table}[tb]
  \centering
  {\footnotesize
  \setlength{\tabcolsep}{3pt}
  \renewcommand{\arraystretch}{0.95}
  \fitcol{\begin{tabular}{l cccc}
\toprule
Variant & Qwen3-1.7B & Qwen3-8B & Qwen3-32B & Phi-4 \\
\midrule
\rowcolor{oursrow}InStep & .505 & .647 & .636 & .410 \\
\quad without chained step tokens & +.007 & $-$.004 & $-$.015 & {\color{black!45}$-$.006} \\
\quad without the marker & $-$.005 & $-$.005 & $-$.021 & {\color{black!45}$-$.004} \\
\quad without both & $-$.013 & $-$.004 & $-$.061 & {\color{black!45}$-$.007} \\
\bottomrule
\end{tabular}
}\par}
  \caption{The chained step tokens and the step-start marker on the four models: overall PR-AUC of InStep on
    ReProbe's benchmark (Phi-4: its five released sets) and, below it, the change when a part is removed, in grey when its 95\% paired interval
    includes zero. Mean of three seeds, every row at InStep's
    learning rate ($3\times10^{-3}$), unlike Table~\ref{tab:ablation}, where each row on Qwen3-8B
    has its own.}
  \label{tab:ablation-models}
\end{table}

\paragraph{LoRA classifier.} The LoRA classifier is trained on the same traces and DeepSeek-R1 labels as InStep and read at the last token of each step. It ends level with InStep on both benchmarks ($+0.004$ and $+0.002$, for an overall PR-AUC of 0.651 on ReProbe's) and takes eight times longer to read a trace. We fine-tune Qwen3-8B with rank-16
adapters~\citep{hu2022lora} ($\alpha = 32$, no dropout) on the query, key, value and output
projections of all 36 layers, with a linear head on the last-layer state of each step's last token,
15{,}339{,}521 trained parameters in all. It trains on the same traces and DeepSeek-R1 labels as
InStep (DS), with the same ProcessBench problems removed and the same validation split, for one epoch
of 16 traces per optimiser step, with the same loss, AdamW without weight decay, 5\% warm-up and
clipping. Its peak learning rate was picked on validation PR-AUC with one seed among
$5\times10^{-5}$ (0.663), $1.5\times10^{-4}$ (0.679) and $5\times10^{-4}$ (0.551), a smaller search
than InStep's ten configurations of three seeds each. The reported runs use three seeds at
$1.5\times10^{-4}$, all stable under the rule above.

\paragraph{Qwen3-32B.} Its training split holds 44{,}110 labelled steps against 167{,}355 on Qwen3-8B, so one epoch takes only 510 optimiser steps, and at one epoch no peak learning rate from $5\times10^{-4}$ to $3\times10^{-3}$
gives three stable seeds. Four epochs bring the budget to 2{,}040 optimiser steps, close to the 1{,}966 of one epoch on Qwen3-8B,
and make all three seeds stable, and Table~\ref{tab:reprobe-backbones} reports them. Over the three seeds, overall PR-AUC is $0.592 \pm 0.038$ with one epoch and 0.636 with four.

\paragraph{Seeds and intervals.} Every trained method (InStep, each ablation row, the last-token probe) runs with
three seeds. The seed sets the head's initialisation, the batch order and, for PRM800K labels,
the 100{,}000 training steps drawn. Tables give the mean over seeds of each metric. The standard
deviation of InStep's overall PR-AUC over seeds is 0.004 with DeepSeek-R1 labels, 0.002 with self
labels and 0.006 with PRM800K labels on Qwen3-8B, and 0.002 on Qwen3-1.7B and Phi-4, so bold and
underline marks that separate two rows by a few thousandths on one set carry no weight; the claims
in the text rest on the paired intervals. Intervals are 95\% percentile intervals of paired bootstraps. On ReProbe's benchmark we use 2{,}000 resamples of traces within each set, recomputing every seed's PR-AUC
on each resample, with the ID, OOD and overall intervals taken on the mean of the resampled per-set
differences. On ProcessBench we resample solutions within each subset
(Appendix~\ref{app:processbench}), and at test time, questions.

\section{ReProbe reproduction notes}
\label{app:reprobe-repro}
We use ReProbe's paper (arXiv v5), its code (the repository's single commit, fac0c16) and
its released data: the files of each test set, which store prompts, replies, step labels and
ReProbe's own scores; the training traces with both label sources; the probe checkpoints; and the
best-of-$N$ pools. Baseline rows are cited as printed. These notes list where the release and the
printed tables disagree.

\paragraph{What reproduces.} Our step splitting, PRM scores and token-confidence scores match the
release (Appendix~\ref{app:implementation}). The released hidden-state checkpoints load into our
reimplementation of the head (8{,}140{,}801 parameters on Qwen3-8B) with every key matched. The Phi-4
files reproduce the A+L numbers of ReProbe's Table~9 on its five labelled sets, and the Qwen3-32B
files reproduce Table~5's ReProbe row exactly.

\paragraph{The released probes see the whole trace.} ReProbe's configuration asks to mask
the tokens after the step, but the code combines the masks so that every token after the
step stays visible. We take this for an implementation error, since ReProbe presents its probe as scoring steps during generation. The released probe thus scores each step with the rest of the trace, final
answer included, in view. InStep and the last-token probe see the trace only up to the end of the step. The ReProbe rows of our tables see the whole trace unless they are marked as masked. When we retrain the probe with these tokens masked, it loses 0.005 overall PR-AUC on ReProbe's benchmark. With PRM800K labels on ProcessBench the mask helps it instead (0.897 AUROC against 0.838), so Table~\ref{tab:processbench} gives the masked version, the stronger of the two.

\paragraph{ReProbe's Table 1 (Qwen3-8B).} The uncertainty rows on MATH, GSM8K, ProofNet and StrategyQA do not
use the released labels, as their Random row differs from the released share of incorrect steps
(GSM8K: 0.061 printed, 0.089 from the released labels). We cite them as printed. Of the 728 MATH
test problems, 430 are in PRM800K's training split. This concerns the PRMs trained on PRM800K and
InStep (PRM800K); InStep trained on ReProbe's traces shares no question with the test sets.

\paragraph{ReProbe's Table 4 (Qwen3-1.7B).} The Meetings cell of ReProbe (.505) is a typo for .553, the value
in its released file, which also matches the printed OOD and overall means. The released training
file stores a garbled prompt, so we rebuild the prompt of ReProbe's Figure~9.

\paragraph{ReProbe's Table 5 (Qwen3-32B).} The paper describes these traces as native thinking, but the
released ones use the structured prompt without thinking (an empty thinking block, then
``Reasoning Steps:''); we train and test on the released traces. Two column pairs are printed swapped
(Meetings with Calendar, StrategyQA with ScienceQA). The PRMs' GSM8K column contradicts the stored
scores (Qwen2.5-Math-PRM-7B: .930 printed, .552 from the stored scores), so that PRM's overall
PR-AUC on the released data is 0.566, not 0.613 (Table~\ref{tab:reprobe-backbones}). The released
probe is a different run from Table~5's (0.513 rescored, 0.585 stored); we cite the printed 0.585.

\begin{table}[!htb]
  \centering
  {\footnotesize
  \setlength{\tabcolsep}{4pt}
  \renewcommand{\arraystretch}{0.95}
  \fitcol{\begin{tabular}{l ccc}
\toprule
Method & Qwen3-1.7B & Qwen3-32B & Phi-4 \\
\midrule
\multicolumn{4}{@{}l}{\footnotesize\bfseries\color{black!55}Process reward models} \\
Skywork-PRM-1.5B & -- & .470 & .247 \\
H4-Qwen2.5-PRM-1.5B & -- & .285 & .134 \\
Math-Shepherd-PRM-7B & .268 & -- & .240 \\
RLHFlow-PRM-DeepSeek-8B & .296 & -- & .265 \\
RLHFlow-PRM-Mistral-8B & .228 & -- & .200 \\
Universal-PRM-7B & .362 & .569 & .307 \\
Qwen2.5-Math-7B-PRM800K & .427 & .518 & .360 \\
Qwen2.5-Math-PRM-7B & .421 & .566$^\dagger$ & .337 \\
\addlinespace[3pt]
\multicolumn{4}{@{}l}{\footnotesize\bfseries\color{black!55}ReProbe} \\
ReProbe (GPT-OSS) & \underline{.447} & \underline{.585} & -- \\
ReProbe$_{\text{A+L}}$ (Qwen3-8B) & -- & -- & .319 \\
\addlinespace[3pt]
\multicolumn{4}{@{}l}{\footnotesize\bfseries\color{black!55}Probes trained on InStep's data} \\
Last-token probe & -- & .573 & \underline{.374} \\
\midrule
\multicolumn{4}{@{}l}{\footnotesize\bfseries\color{black!55}Ours} \\
\rowcolor{oursrow}\textbf{InStep} & \textbf{.505} & \textbf{.636} & \textbf{.410} \\
\addlinespace[2pt]
\scriptsize $\Delta$ InStep vs. best other row & \scriptsize \textcolor{gaincol}{+.058} & \scriptsize \textcolor{gaincol}{+.051} & \scriptsize \textcolor{gaincol}{+.036} \\
\bottomrule
\end{tabular}
}\par}
  \caption{PR-AUC ($\uparrow$) on the other three models: Qwen3-1.7B (native thinking) and Qwen3-32B (mean of
    the 8 sets) and Phi-4 (mean of the five released sets). ReProbe's rows and the PRMs are taken as printed in ReProbe~\citep{ni2026reprobe}, with the label source it gives in parentheses (GPT-OSS: GPT-OSS-120B~\citep{openai2025gptoss}). ReProbe does not report every method on every model, which a dash marks. On Phi-4 it reports only its A+L probe, which reads each token's attention weights over the preceding tokens and the logits of its most likely next tokens; the last-token probe was not run on Qwen3-1.7B. InStep: mean of three seeds, trained on GPT-OSS labels (Qwen3) and
    Qwen3-8B labels (Phi-4). $^\dagger$From ReProbe's released scores; printed: .613.}
  \label{tab:reprobe-backbones}
\end{table}

\paragraph{ReProbe's Tables 2 and 3 (test-time use).} The release does not reproduce them, so
Table~\ref{tab:tts} recomputes every row in one harness. The released GSM8K pool, graded with
ReProbe's own answer parser on its first ten candidates, gives pass@1 92.0, pass@10 97.2 and
majority 93.7, against 95.6, 99.2 and 97.6 printed, so the released pools are not the generations
behind Table~3, and no beam search with $B = 5$ and $N = 5$ is released. Our beam search keeps
$B = 5$ traces and samples $N = 5$ one-line continuations from
each (temperature 1.0, top-$p$ 0.95, top-$k$ 50), with the same sampling seed per question for every
verifier. MATH, GSM8K, Calendar, StrategyQA and ScienceQA are graded programmatically; Qwen3-32B
judges ProofNet, Trips and Meetings against the reference solution.

\section{ProcessBench protocol}
\label{app:processbench}
\begin{table*}[t]
  \centering
  {\footnotesize
  \setlength{\tabcolsep}{3.5pt}
  \renewcommand{\arraystretch}{0.95}
  \fitpage{\begin{tabular}{l ccc ccc ccc ccc}
\toprule
 & \multicolumn{3}{c}{GSM8K} & \multicolumn{3}{c}{MATH} & \multicolumn{3}{c}{OlympiadBench} & \multicolumn{3}{c}{Omni-MATH} \\
\cmidrule(lr){2-4} \cmidrule(lr){5-7} \cmidrule(lr){8-10} \cmidrule(lr){11-13}
Method & AUROC & PR-AUC & F1 & AUROC & PR-AUC & F1 & AUROC & PR-AUC & F1 & AUROC & PR-AUC & F1 \\
\midrule
\multicolumn{13}{@{}l}{\footnotesize\bfseries\color{black!55}Uncertainty scores} \\
MaxProb & .693 & .315 & .265 & .719 & .279 & .240 & .727 & .243 & .185 & .732 & .340 & .255 \\
P(No), prompted$^{\ast}$ & .899 & .663 & .599 & .896 & .609 & .569 & .899 & .548 & .515 & .881 & .601 & .511 \\
\addlinespace[3pt]
\multicolumn{13}{@{}l}{\footnotesize\bfseries\color{black!55}Process reward models} \\
Qwen2.5-Math-7B-PRM800K & .942 & .792 & .702 & .930 & .736 & .648 & .910 & .613 & .511 & .894 & .615 & .485 \\
Qwen2.5-Math-PRM-7B & \textbf{.969} & \textbf{.904} & \textbf{.802} & \textbf{.966} & \textbf{.853} & \textbf{.758} & \textbf{.951} & \textbf{.766} & \textbf{.632} & \underline{.936} & \underline{.744} & .601 \\
\addlinespace[3pt]
\multicolumn{13}{@{}l}{\footnotesize\bfseries\color{black!55}ReProbe} \\
ReProbe (self) & .902 & .701 & .616 & .896 & .600 & .544 & .888 & .537 & .495 & .878 & .591 & .510 \\
ReProbe (DS) & .929 & .775 & .650 & .911 & .634 & .571 & .909 & .590 & .534 & .897 & .650 & .525 \\
\midrule
\multicolumn{13}{@{}l}{\footnotesize\bfseries\color{black!55}Ours} \\
\rowcolor{oursrow}\textbf{InStep} (self) & .943 & .781 & .667 & .933 & .727 & .659 & .928 & .680 & .599 & .917 & .721 & .597 \\
\rowcolor{oursrow}\textbf{InStep} (DS) & .947 & .799 & .686 & .939 & .744 & .653 & .931 & .689 & .585 & .922 & .733 & \underline{.603} \\
\rowcolor{oursrow}\textbf{InStep} (PRM800K) & \underline{.953} & \underline{.839} & \underline{.709} & \underline{.953} & \underline{.799} & \underline{.694} & \underline{.950} & \underline{.731} & \underline{.619} & \textbf{.939} & \textbf{.757} & \textbf{.622} \\
\bottomrule
\end{tabular}
}\par}
  \caption{ProcessBench per subset (Qwen3-8B) for the rows of Table~\ref{tab:processbench}
    other than the probes trained on InStep's data.
    AUROC, PR-AUC and F1 are all $\uparrow$. AUROC and PR-AUC: the labelled first error against the earlier steps and the steps of correct
    solutions. F1: ProcessBench's F1 at a threshold set on 20 solutions, mean of 20 draws.
    \textbf{Bold}: best; \underline{underlined}: second.}
  \label{tab:processbench-sets}
\end{table*}

Each ProcessBench solution is rewritten in ReProbe's reply format (``- Step $k$:'' followed by the
step, one step per line) and read by Qwen3-8B in its chat format; every method scores the same
steps. A solution's predicted first error is its first step whose score passes the threshold, and
a correct solution is predicted correct when no step passes it. ProcessBench's F1 is the harmonic
mean of the accuracy on erroneous solutions (exact first-error step) and on correct ones. For each
subset we draw 20 solutions, stratified by label, pick the threshold that maximises F1 on them,
apply it to the rest, and average over 20 draws. The draws use the random seeds 0 to 19 and are the same for every method, and the candidate thresholds are quantiles of the scores of the 20 solutions. This needs a handful of labelled solutions,
so the F1 is not comparable with published ProcessBench F1, which fixes the threshold without test
labels. At the usual threshold of 0.5, Qwen2.5-Math-PRM-7B reaches 0.722 F1 and InStep (PRM800K) 0.443, so InStep's threshold has to be set on labelled solutions. Our protocol can be reproduced in practice, unlike an oracle threshold, and avoids the validation threshold of ReProbe's benchmark, whose
prevalence differs. Intervals on AUROC and PR-AUC come from 2{,}000 bootstrap resamples of
solutions within each subset, shared across methods.

The last-token probe trained on DeepSeek-R1 labels does better on ProcessBench than the one trained on PRM800K labels in Table~\ref{tab:processbench}, with 0.850 AUROC, 0.466 PR-AUC and 0.376 F1, and ends 0.085 AUROC below InStep (DS).

\section{Best-of-$N$ and beam search}
\label{app:tts}
In best-of-$N$~\citep{snell2024scaling}, the model writes $N$ candidate solutions and a verifier, InStep or a baseline, picks
one. In beam search, $B = 5$ beams are kept, $N = 5$ continuations are sampled at each step and the
best-scored ones go on. In both, a solution is scored by its worst step. We compare InStep with
Qwen2.5-Math-PRM-7B, Qwen2.5-Math-7B-PRM800K and ReProbe's probes, every row recomputed
in one harness with the same grading (Appendix~\ref{app:reprobe-repro}). Table~\ref{tab:tts} also gives the abstention scores of Section~\ref{sec:results-abstention}.

\begin{table}[!htb]
  \centering
  {\footnotesize
  \setlength{\tabcolsep}{2.6pt}
  \renewcommand{\arraystretch}{0.95}
  \fitcol{\begin{tabular}{@{}l ccc ccc c@{}}
\toprule
 & \multicolumn{3}{c}{Best-of-$N$$\uparrow$} & \multicolumn{3}{c}{Beam search$\uparrow$} & Abst. \\
\cmidrule(lr){2-4} \cmidrule(lr){5-7}
Method & ID & OOD & All & ID & OOD & All & AURC$\downarrow$ \\
\midrule
\multicolumn{8}{@{}l}{\footnotesize\bfseries\color{black!55}No verifier} \\
Single $\mid$ random & 71.5 & 38.6 & 50.9 & 70.8 & \textbf{48.9} & 58.3 & .476 \\
\addlinespace[1.5pt]
\multicolumn{8}{@{}l}{\footnotesize\bfseries\color{black!55}Process reward models} \\
7B-PRM800K & 78.5 & 39.4 & 54.1 & 75.2 & 46.9 & 59.0 & .212 \\
Math-PRM-7B & \textbf{80.3} & 40.3 & \textbf{55.3} & \textbf{79.0} & 47.1 & \underline{60.8} & .192 \\
\addlinespace[1.5pt]
\multicolumn{8}{@{}l}{\footnotesize\bfseries\color{black!55}ReProbe} \\
ReProbe (self) & 77.8 & \textbf{41.5} & \underline{55.1} & 78.0 & 47.4 & 60.5 & .181 \\
ReProbe (DS) & 77.4 & 40.7 & 54.5 & 77.3 & 46.3 & 59.6 & .189 \\
\midrule
\multicolumn{8}{@{}l}{\footnotesize\bfseries\color{black!55}Ours} \\
\rowcolor{oursrow}\textbf{InStep} (self) & 78.9 & \underline{41.2} & \textbf{55.3} & 78.5 & \underline{48.1} & \textbf{61.1} & \textbf{.172} \\
\rowcolor{oursrow}\textbf{InStep} (DS) & \underline{79.1} & 41.1 & \textbf{55.3} & \underline{78.7} & 46.5 & 60.3 & \underline{.173} \\
\bottomrule
\end{tabular}
}\par}
  \caption{Answer accuracy (\%) when each verifier chooses among candidates on Qwen3-8B, recomputed in
    one harness. Best-of-$N$: ReProbe's released pools ($N = 10$, 5 on Calendar), eight sets.
    Beam search: our search ($B = N = 5$, 300 questions per set, 193 on Calendar), seven sets
    (no Meetings, as in ReProbe).  Abst.: area under the risk-coverage curve when the least trusted traces of the eight test sets are set aside (lower is better). PRMs: Qwen2.5-Math models. Per-set scores, the other best-of-$N$ rows and ReProbe's printed beam rows: Tables~\ref{tab:tts-bon-sets} and~\ref{tab:tts-beam-sets}.}
  \label{tab:tts}
\end{table}

\begin{table*}[t]
  \centering
  {\footnotesize
  \setlength{\tabcolsep}{4pt}
  \renewcommand{\arraystretch}{0.95}
  \fitpage{\begin{tabular}{l cccccccc ccc}
\toprule
Method & MATH & GSM8K & ProofNet & Trips & Meet. & Cal. & StrQA & SciQA & ID & OOD & All \\
\midrule
\multicolumn{12}{@{}l}{\footnotesize\bfseries\color{black!55}No verifier} \\
Pass@1 (one candidate) & 68.6 & 92.0 & 53.9 & 2.2 & 4.0 & 26.7 & 71.8 & 88.2 & 71.5 & 38.6 & 50.9 \\
Pass@$N$ (oracle) & \textbf{85.9} & \textbf{97.2} & -- & -- & -- & \textbf{55.5} & \textbf{89.2} & \textbf{96.8} & -- & -- & -- \\
Majority vote & 76.1 & 94.1 & -- & -- & -- & 30.5 & \underline{74.4} & 89.8 & -- & -- & -- \\
\addlinespace[3pt]
\multicolumn{12}{@{}l}{\footnotesize\bfseries\color{black!55}Process reward models} \\
H4-Qwen2.5-PRM-1.5B & 68.7 & 92.1 & 54.7 & 2.5 & 4.5 & 23.0 & 69.2 & 87.8 & 71.8 & 37.4 & 50.3 \\
Math-Shepherd-PRM-7B & 73.4 & 94.4 & 58.0 & 1.2 & 5.0 & 27.0 & 74.2 & 89.8 & 75.2 & 39.5 & 52.9 \\
RLHFlow-PRM-DeepSeek-8B & 69.1 & 92.7 & 51.8 & 3.4 & 3.0 & \underline{31.5} & 73.2 & 89.8 & 71.2 & 40.2 & 51.8 \\
RLHFlow-PRM-Mistral-8B & 70.1 & 94.1 & 53.1 & 1.9 & \textbf{8.0} & 29.0 & 72.6 & 89.6 & 72.4 & 40.2 & 52.3 \\
Universal-PRM-7B & 77.9 & 95.7 & 62.8 & \textbf{9.1} & 6.5 & 25.5 & 71.8 & 89.2 & 78.8 & 40.4 & 54.8 \\
Qwen2.5-Math-7B-PRM800K & 76.5 & 95.2 & 63.9 & 3.8 & 6.5 & 26.0 & 71.2 & 89.6 & 78.5 & 39.4 & 54.1 \\
Qwen2.5-Math-PRM-7B & \underline{79.1} & \underline{95.9} & \textbf{66.0} & 5.3 & 5.5 & 28.5 & 72.0 & 90.4 & \textbf{80.3} & 40.3 & \textbf{55.3} \\
\addlinespace[3pt]
\multicolumn{12}{@{}l}{\footnotesize\bfseries\color{black!55}ReProbe} \\
ReProbe (self) & 76.1 & 95.2 & 62.0 & 6.6 & \textbf{8.0} & 29.5 & 72.2 & \underline{91.4} & 77.8 & \textbf{41.5} & \underline{55.1} \\
ReProbe (DS) & 76.5 & 94.9 & 60.9 & 7.2 & \underline{7.0} & 27.5 & 71.4 & 90.6 & 77.4 & 40.7 & 54.5 \\
\midrule
\multicolumn{12}{@{}l}{\footnotesize\bfseries\color{black!55}Ours} \\
\rowcolor{oursrow}\textbf{InStep} (self) & 76.4 & 95.0 & 65.4 & \underline{8.2} & 6.8 & 27.3 & 72.1 & 91.3 & 78.9 & \underline{41.2} & \textbf{55.3} \\
\rowcolor{oursrow}\textbf{InStep} (DS) & 76.6 & 95.0 & \underline{65.8} & 8.1 & 6.5 & 28.0 & 71.7 & 90.9 & \underline{79.1} & 41.1 & \textbf{55.3} \\
\bottomrule
\end{tabular}
}\par}
  \caption{Best-of-$N$ accuracy (\%, $\uparrow$) per set on ReProbe's released Qwen3-8B pools ($N = 10$, 5 on
    Calendar), the full version of Table~\ref{tab:tts}. Every verifier is scored in one harness;
    ProofNet, Trips and Meetings are judged by Qwen3-32B against the reference solution, for
    candidate 0 and every verifier's pick only, so pass@$N$ and majority vote are missing there.
    \textbf{Bold}: best; \underline{underlined}: second.}
  \label{tab:tts-bon-sets}
\end{table*}

\begin{table*}[t]
  \centering
  {\footnotesize
  \setlength{\tabcolsep}{4pt}
  \renewcommand{\arraystretch}{0.95}
  \fitpage{\begin{tabular}{l ccccccc ccc}
\toprule
Method & MATH & GSM8K & ProofNet & Trips & Cal. & StrQA & SciQA & ID & OOD & All \\
\midrule
\multicolumn{11}{@{}l}{\footnotesize\bfseries\color{black!55}Printed in ReProbe (its search and grading)} \\
Qwen2.5-Math-7B-PRM800K & \textbf{89.8} & 80.4 & \underline{95.2} & 13.1 & \underline{45.0} & 86.7 & 91.2 & 88.5 & 59.0 & 71.6 \\
Qwen2.5-Math-PRM-7B & \underline{88.1} & 95.4 & 93.6 & 13.1 & 41.5 & 79.2 & 83.6 & \underline{92.4} & 54.4 & 70.7 \\
ReProbe (self) & 84.1 & \underline{97.3} & 90.6 & \textbf{15.6} & 40.5 & \underline{91.2} & \underline{92.8} & 90.7 & \underline{60.0} & \underline{73.2} \\
ReProbe (DS) & 86.8 & \textbf{98.8} & \textbf{95.6} & \underline{13.4} & \textbf{48.0} & \textbf{96.7} & \textbf{96.7} & \textbf{93.7} & \textbf{63.7} & \textbf{76.6} \\
\addlinespace[3pt]
\multicolumn{11}{@{}l}{\footnotesize\bfseries\color{black!55}Our search ($B = N = 5$), same questions and sampling seeds} \\
Random step scores & 68.0 & 92.3 & 52.0 & 5.7 & 30.6 & 74.0 & 85.3 & 70.8 & 48.9 & 58.3 \\
Qwen2.5-Math-7B-PRM800K & 71.3 & 95.3 & 59.0 & 5.7 & 23.3 & 70.3 & 88.3 & 75.2 & 46.9 & 59.0 \\
Qwen2.5-Math-PRM-7B & 78.0 & \underline{97.3} & 61.7 & 4.3 & 23.8 & 72.3 & 88.0 & 79.0 & 47.1 & 60.8 \\
ReProbe (self) & 75.0 & 95.3 & 63.7 & 5.0 & 24.9 & 70.3 & 89.3 & 78.0 & 47.4 & 60.5 \\
ReProbe (DS) & 76.0 & 94.7 & 61.3 & 3.3 & 23.8 & 69.3 & 88.7 & 77.3 & 46.3 & 59.6 \\
\rowcolor{oursrow}\textbf{InStep} (self) & 75.4 & 95.4 & 64.6 & 4.3 & 27.1 & 71.1 & 89.8 & 78.5 & 48.1 & 61.1 \\
\rowcolor{oursrow}\textbf{InStep} (DS) & 76.2 & 95.6 & 64.2 & 2.1 & 26.6 & 69.0 & 88.4 & 78.7 & 46.5 & 60.3 \\
\bottomrule
\end{tabular}
}\par}
  \caption{Beam search accuracy (\%, $\uparrow$) per set (Qwen3-8B). Top: ReProbe's Table~2 as printed, with
    its own search and grading, which its release does not let us reproduce. Bottom: our search
    ($B = N = 5$), every arm on the same questions with the same sampling seed; InStep is compared
    with these rows only. \textbf{Bold}: best; \underline{underlined}: second, over all rows.}
  \label{tab:tts-beam-sets}
\end{table*}

\paragraph{Best-of-$N$.} In best-of-$N$ (Table~\ref{tab:tts}), InStep ends level with Qwen2.5-Math-PRM-7B and with ReProbe's probes over the eight sets, all within 0.8 points. Choosing among candidates pays, with 4.4 points over a single candidate. None of them does clearly better than majority vote~\citep{wang2023selfconsistency}, though.
The vote is only defined on the five sets whose answers can be compared, since the proofs and plans of
the three others are graded by a judge, and on these five it reaches 73.0\% without any verifier,
against 72.4\% for InStep ($-0.6$), 72.9\% for ReProbe and 73.2\% for
Qwen2.5-Math-PRM-7B (Table~\ref{tab:tts-bon-sets}).

\paragraph{Beam search.} Beam search leads to the same conclusion (Table~\ref{tab:tts}). InStep is level with the released ReProbe probes and with Qwen2.5-Math-PRM-7B, all within 1.5 points, and 2.0 to 2.8 points above random step scores.

\section{Additional results}
\label{app:additional}
\begin{table}[!htb]
  \centering\small
  \begin{tabular}{l ccc}
\toprule
Qwen3 model & 1.7B & 8B & 32B \\
\midrule
Qwen2.5-Math-PRM-7B & .421 & .565 & .566 \\
ReProbe & \underline{.447} & \underline{.604} & \underline{.585} \\
\rowcolor{oursrow}InStep & \textbf{.505} & \textbf{.652} & \textbf{.636} \\
\bottomrule
\end{tabular}

  \caption{Overall PR-AUC ($\uparrow$) on the three Qwen3 models, which are not one controlled sweep (label
    sources in Table~\ref{tab:training-data}; self labels on Qwen3-8B).}
  \label{tab:size}
\end{table}

\begin{figure*}[tb]
  \centering
  \begin{tikzpicture}
\begin{axis}[name=a, width=0.50\textwidth, height=4.3cm, tick label style={font=\footnotesize}, label style={font=\small}, title style={font=\small, yshift=-4pt},
  title={Qwen3-8B, eight test sets}, xmin=0, xmax=37, ymin=0.38, ymax=0.70,
  xtick={4,8,12,16,20,24,28,32,36}, xticklabels={}, ylabel={Probe PR-AUC},
  yticklabel style={/pgf/number format/fixed, /pgf/number format/precision=2}, clip=false]
\addplot[neutraldark, mark=none, line width=1.0pt] coordinates {(4,0.402) (8,0.428) (12,0.475) (16,0.509) (20,0.576) (24,0.589) (28,0.585) (32,0.578) (36,0.577)};
\addplot[prmcol, mark=none, line width=1.0pt] coordinates {(4,0.408) (8,0.447) (12,0.462) (16,0.519) (20,0.613) (24,0.627) (28,0.624)};
\addplot[draw=none, fill=rpcol, fill opacity=0.18] coordinates {(4,0.436) (8,0.443) (12,0.482) (16,0.530) (20,0.592) (24,0.615) (28,0.595) (32,0.588) (36,0.575) (36,0.568) (32,0.578) (28,0.584) (24,0.611) (20,0.586) (16,0.500) (12,0.473) (8,0.435) (4,0.417)} -- cycle;
\addplot[rpcol, mark=none, line width=1.0pt] coordinates {(4,0.425) (8,0.438) (12,0.479) (16,0.516) (20,0.589) (24,0.613) (28,0.591) (32,0.582) (36,0.573)};
\addplot[draw=none, fill=instepdark, fill opacity=0.18] coordinates {(4,0.425) (8,0.447) (12,0.478) (16,0.525) (20,0.607) (24,0.652) (28,0.651) (32,0.652) (36,0.650) (36,0.643) (32,0.648) (28,0.650) (24,0.647) (20,0.584) (16,0.509) (12,0.455) (8,0.437) (4,0.413)} -- cycle;
\addplot[instepdark, mark=none, line width=1.6pt] coordinates {(4,0.419) (8,0.441) (12,0.468) (16,0.516) (20,0.599) (24,0.650) (28,0.651) (32,0.650) (36,0.647)};
\node[font=\footnotesize, text=instepdark, anchor=south east, inner sep=2pt] at (axis cs:36.8,0.655) {\textbf{InStep} step token};
\node[font=\footnotesize, text=prmcol, anchor=west, inner sep=2pt] at (axis cs:28.3,0.622) {PRM separator};
\node[font=\footnotesize, text=rpcol, anchor=north east, inner sep=2pt] at (axis cs:36.8,0.566) {ReProbe representation};
\node[font=\footnotesize, text=neutraldark, anchor=north east, inner sep=2pt] at (axis cs:36.8,0.522) {last text token};
\end{axis}
\begin{axis}[at={(a.south west)}, anchor=north west, yshift=-2.5mm, width=0.50\textwidth, height=2.9cm,
  tick label style={font=\footnotesize}, label style={font=\small}, scaled y ticks=false,
  xmin=0, xmax=37, ymin=-0.026, ymax=0.012, xtick={4,8,12,16,20,24,28,32,36}, xlabel={Layer}, ytick={-0.02,0},
  yticklabel style={/pgf/number format/fixed, /pgf/number format/precision=2},
  ylabel={Change when\\offsets zeroed}, ylabel style={align=center, font=\footnotesize}, clip=false]
\draw[neutraldark, line width=0.4pt] (axis cs:0,0) -- (axis cs:37,0);
\draw[draw=black, fill=instepdark, line width=0.4pt] (axis cs:0.6,0) rectangle (axis cs:9.4,0.0014);
\node[font=\footnotesize, anchor=south, inner sep=2pt] at (axis cs:5,0.0014) {$+.001$};
\node[font=\footnotesize, anchor=north, inner sep=2pt, text=neutraldark] at (axis cs:5,-0.0161) {layers 1--9};
\draw[draw=black, fill=instepdark, line width=0.4pt] (axis cs:9.6,0) rectangle (axis cs:18.4,-0.0182);
\node[font=\footnotesize, anchor=center, text=white] at (axis cs:14,-0.0091) {$\mathbf{-.018}$};
\node[font=\footnotesize, anchor=south, inner sep=2pt, text=neutraldark] at (axis cs:14,0.0005) {10--18};
\draw[draw=black, fill=instepdark, line width=0.4pt] (axis cs:18.6,0) rectangle (axis cs:27.4,-0.0001);
\node[font=\footnotesize, anchor=south, inner sep=2pt] at (axis cs:23,0.0005) {$.000$};
\node[font=\footnotesize, anchor=north, inner sep=2pt, text=neutraldark] at (axis cs:23,-0.0161) {19--27};
\draw[draw=black, fill=instepdark, line width=0.4pt] (axis cs:27.6,0) rectangle (axis cs:36.4,0.0031);
\node[font=\footnotesize, anchor=south, inner sep=2pt] at (axis cs:32,0.0031) {$+.003$};
\node[font=\footnotesize, anchor=north, inner sep=2pt, text=neutraldark] at (axis cs:32,-0.0161) {28--36};
\end{axis}
\begin{axis}[at={(a.east)}, anchor=west, xshift=1.35cm, width=0.37\textwidth, height=4.3cm, tick label style={font=\footnotesize}, label style={font=\small}, title style={font=\small, yshift=-4pt},
  title={Phi-4, validation split}, xmin=0, xmax=41, ymin=0.25, ymax=0.62, xtick={8,16,24,32,40}, xlabel={Layer},
  yticklabel style={/pgf/number format/fixed, /pgf/number format/precision=2}, clip=false]
\addplot[neutraldark, mark=none, line width=1.0pt] coordinates {(4,0.277) (8,0.367) (12,0.401) (16,0.433) (20,0.470) (24,0.467) (28,0.459) (32,0.456) (36,0.454) (40,0.432)};
\addplot[instepdark, mark=none, line width=1.6pt] coordinates {(4,0.305) (8,0.391) (12,0.422) (16,0.482) (20,0.539) (24,0.563) (28,0.569) (32,0.577) (36,0.583) (40,0.570)};
\node[font=\footnotesize, text=instepdark, anchor=south east, inner sep=2pt] at (axis cs:40,0.588) {\textbf{InStep} step token};
\node[font=\footnotesize, text=neutraldark, anchor=north east, inner sep=2pt] at (axis cs:40,0.428) {text token};
\end{axis}
\end{tikzpicture}
  \caption{Where the step signal builds up. PR-AUC of one linear probe, fitted on DeepSeek-R1-labelled
    steps, on the state each verifier reads at every fourth layer. Left: Qwen3-8B, with InStep's step
    token and the pooled representation of ReProbe's head retrained on that layer (three seeds, bands
    give their range), the text token that ends the step, which the last-token probe reads, and the separator
    Qwen2.5-Math-PRM-7B reads after the step (that model has 28 layers). Below it: change in InStep's
    test PR-AUC (0.647) when the trained offsets of one quarter of the layers are set to zero, without
    retraining. Right: Phi-4, one seed. The step token and ReProbe's representation were trained on
    these labels; the other states were not.}
  \label{fig:signal-depth}
\end{figure*}
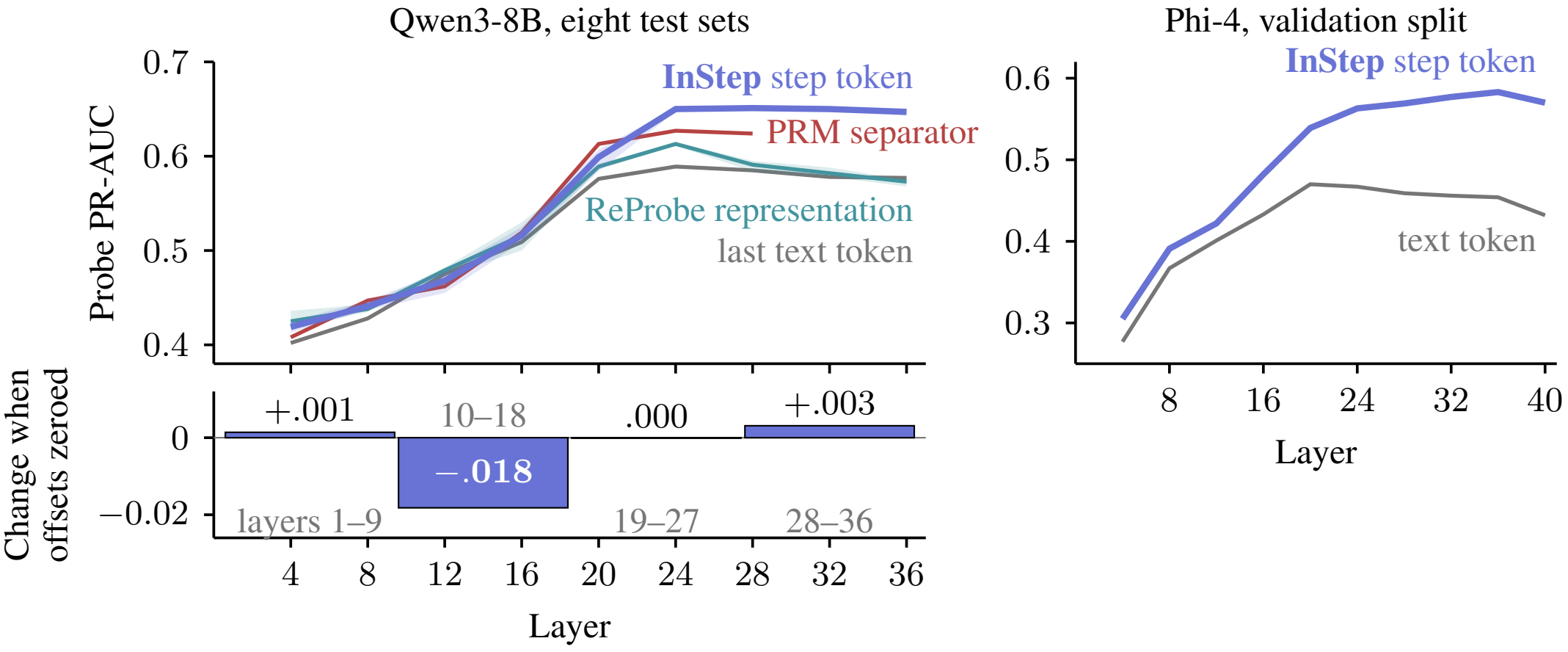

\paragraph{Where the signal builds up.} We fit the same linear probe, layer by layer, to the state each verifier reads
(Figure~\ref{fig:signal-depth}, left): InStep's step token, the text token at the end of the step that the last-token probe
reads, the pooled representation of ReProbe's head retrained on that layer, and the separator that
Qwen2.5-Math-PRM-7B reads after the step. Up to layer 16 the four stay within 0.023 of one another, and
each has its steepest rise between layers 16 and 20. Above, only the step token keeps what it gained,
and the same holds on Phi-4 (right). The offsets matter just below that rise. When we zero the
trained offsets of one quarter of the layers at a time, without retraining (bars under the left
panel), only layers 10 to 18 cost anything. The step token and ReProbe's representation were
shaped by these labels before the probe reads them, so the figure says where the signal can be read,
not how it is computed.

\paragraph{Baselines printed by ReProbe.} The training-free uncertainty scores are MaxProb, MaxEntropy and
Perplexity~\citep{fadeeva2023polygraph}, Self-Certainty~\citep{kang2025selfcertainty},
CCP~\citep{fadeeva2024ccp}, P(True)~\citep{kadavath2022know}, Semantic Entropy and Lexical
Similarity~\citep{kuhn2023semantic}, and Degree Matrix~\citep{lin2024generating}. The PRMs, which are separate
models that read the trace, are Skywork-PRM-1.5B~\citep{he2024skywork},
H4-Qwen2.5-PRM-1.5B~\citep{h4prm2025}, Math-Shepherd-PRM-7B~\citep{wang2024mathshepherd}, the two
RLHFlow PRMs~\citep{xiong2024rlhflow}, Universal-PRM-7B~\citep{tan2025aurora},
Qwen2.5-Math-7B-PRM800K and Qwen2.5-Math-PRM-7B~\citep{zhang2025lessons}.

\begin{figure}[!htb]
  \centering
  \begin{tikzpicture}
\begin{axis}[width=\linewidth, height=4.6cm, tick label style={font=\footnotesize}, label style={font=\small},
  xmin=0, xmax=100, ymin=0, ymax=50, xtick={0,25,50,75,100},
  xlabel={Traces kept (\%)}, ylabel={Kept traces with an error (\%)},
  legend style={font=\footnotesize, at={(0.03,0.97)}, anchor=north west, cells={anchor=west}},
  legend image code/.code={\draw[#1] (0cm,0cm) -- (0.4cm,0cm);}]
\addplot[neutraldark, mark=none, line width=1.0pt, densely dashed] coordinates {(1,6.9) (2,7.0) (3,9.4) (4,10.5) (5,10.6) (6,10.6) (7,10.6) (8,10.6) (9,10.2) (10,10.9) (11,11.2) (12,12.1) (13,11.7) (14,11.8) (15,12.2) (16,12.1) (17,12.9) (18,12.9) (19,13.5) (20,14.3) (21,14.5) (22,14.7) (23,14.4) (24,14.9) (25,15.8) (26,15.7) (27,15.8) (28,15.9) (29,15.9) (30,16.2) (31,16.4) (32,16.5) (33,17.0) (34,17.4) (35,17.9) (36,18.1) (37,18.7) (38,19.5) (39,19.7) (40,20.0) (41,20.5) (42,21.3) (43,21.7) (44,22.2) (45,22.2) (46,22.3) (47,22.4) (48,22.9) (49,23.7) (50,24.0) (51,24.4) (52,24.6) (53,25.0) (54,25.2) (55,25.4) (56,25.7) (57,26.3) (58,26.6) (59,27.0) (60,27.2) (61,27.8) (62,28.2) (63,28.6) (64,29.0) (65,29.4) (66,29.8) (67,30.5) (68,30.9) (69,31.3) (70,31.6) (71,31.9) (72,32.4) (73,32.7) (74,33.3) (75,33.8) (76,34.4) (77,34.8) (78,35.3) (79,36.0) (80,36.6) (81,37.2) (82,37.8) (83,38.4) (84,38.9) (85,39.5) (86,40.0) (87,40.6) (88,41.3) (89,41.8) (90,42.3) (91,42.8) (92,43.4) (93,43.8) (94,44.5) (95,45.0) (96,45.6) (97,46.0) (98,46.6) (99,47.1) (100,47.6)};
\addlegendentry{MaxProb (.251)}
\addplot[prmcol, mark=none, line width=1.0pt] coordinates {(1,0.0) (2,0.0) (3,1.2) (4,0.9) (5,1.4) (6,1.2) (7,1.5) (8,1.3) (9,1.2) (10,1.4) (11,1.6) (12,1.5) (13,1.4) (14,1.3) (15,1.6) (16,1.5) (17,2.1) (18,2.2) (19,2.8) (20,3.0) (21,3.5) (22,4.0) (23,4.1) (24,4.3) (25,4.8) (26,5.3) (27,5.9) (28,5.9) (29,6.1) (30,6.6) (31,6.7) (32,6.8) (33,6.8) (34,7.1) (35,7.1) (36,7.8) (37,8.6) (38,9.0) (39,9.5) (40,10.1) (41,10.2) (42,11.1) (43,11.6) (44,12.3) (45,13.2) (46,13.4) (47,14.2) (48,14.9) (49,15.4) (50,16.1) (51,16.8) (52,17.3) (53,17.9) (54,18.5) (55,19.1) (56,19.5) (57,20.1) (58,21.1) (59,21.8) (60,22.6) (61,23.1) (62,23.7) (63,24.5) (64,25.1) (65,25.9) (66,26.8) (67,27.3) (68,28.3) (69,29.3) (70,30.1) (71,30.7) (72,31.5) (73,32.1) (74,32.8) (75,33.5) (76,34.2) (77,35.0) (78,35.5) (79,36.1) (80,36.7) (81,37.2) (82,37.8) (83,38.5) (84,39.0) (85,39.7) (86,40.2) (87,40.7) (88,41.4) (89,42.0) (90,42.5) (91,43.1) (92,43.5) (93,44.0) (94,44.6) (95,45.1) (96,45.6) (97,46.0) (98,46.6) (99,47.0) (100,47.6)};
\addlegendentry{PRM-7B (.192)}
\addplot[rpcol, mark=none, line width=1.0pt] coordinates {(1,0.0) (2,1.8) (3,1.2) (4,0.9) (5,0.7) (6,0.6) (7,1.0) (8,1.3) (9,1.6) (10,1.8) (11,2.9) (12,3.2) (13,3.3) (14,3.3) (15,3.5) (16,3.7) (17,3.9) (18,4.1) (19,3.9) (20,4.2) (21,4.5) (22,5.3) (23,5.5) (24,6.0) (25,6.1) (26,6.2) (27,6.7) (28,6.8) (29,6.8) (30,7.3) (31,7.6) (32,8.0) (33,8.2) (34,8.5) (35,9.0) (36,9.3) (37,9.5) (38,9.5) (39,9.8) (40,10.2) (41,10.6) (42,10.8) (43,11.2) (44,11.7) (45,12.2) (46,13.0) (47,13.5) (48,13.8) (49,14.3) (50,14.9) (51,15.8) (52,16.5) (53,17.3) (54,18.1) (55,18.4) (56,19.0) (57,19.6) (58,20.1) (59,20.8) (60,21.1) (61,21.7) (62,22.3) (63,23.1) (64,23.7) (65,24.2) (66,24.7) (67,25.4) (68,26.1) (69,27.0) (70,27.7) (71,28.3) (72,29.2) (73,29.9) (74,30.7) (75,31.5) (76,32.1) (77,32.9) (78,33.5) (79,34.4) (80,35.1) (81,35.8) (82,36.5) (83,37.3) (84,38.0) (85,38.7) (86,39.4) (87,40.0) (88,40.7) (89,41.4) (90,42.0) (91,42.6) (92,43.2) (93,43.8) (94,44.3) (95,44.9) (96,45.5) (97,46.1) (98,46.6) (99,47.1) (100,47.6)};
\addlegendentry{ReProbe (.189)}
\addplot[instepdark, mark=none, line width=1.6pt] coordinates {(1,0.0) (2,0.0) (3,0.0) (4,0.0) (5,0.0) (6,0.0) (7,0.0) (8,0.0) (9,0.0) (10,0.0) (11,0.5) (12,0.7) (13,0.9) (14,1.1) (15,1.1) (16,1.2) (17,1.3) (18,1.3) (19,1.4) (20,1.4) (21,1.6) (22,1.8) (23,1.9) (24,2.4) (25,2.5) (26,2.8) (27,3.1) (28,3.1) (29,3.6) (30,4.0) (31,4.3) (32,4.6) (33,5.1) (34,5.3) (35,5.7) (36,6.0) (37,6.3) (38,6.4) (39,6.7) (40,7.1) (41,7.7) (42,8.3) (43,8.9) (44,9.5) (45,10.2) (46,10.6) (47,11.0) (48,11.4) (49,11.9) (50,12.4) (51,12.9) (52,13.5) (53,14.2) (54,14.8) (55,15.3) (56,16.2) (57,16.8) (58,17.6) (59,18.4) (60,19.4) (61,20.1) (62,20.9) (63,21.7) (64,22.5) (65,23.3) (66,24.1) (67,25.0) (68,25.9) (69,26.6) (70,27.4) (71,28.2) (72,29.0) (73,29.8) (74,30.5) (75,31.3) (76,32.1) (77,32.9) (78,33.6) (79,34.3) (80,35.1) (81,35.8) (82,36.5) (83,37.2) (84,37.9) (85,38.6) (86,39.3) (87,39.9) (88,40.6) (89,41.3) (90,41.9) (91,42.5) (92,43.1) (93,43.7) (94,44.3) (95,44.8) (96,45.4) (97,46.0) (98,46.5) (99,47.0) (100,47.6)};
\addlegendentry{\textbf{InStep} (.173)}
\end{axis}
\end{tikzpicture}
  \caption{Abstention on Qwen3-8B, the eight test sets pooled (2{,}832 traces). A trace is scored by
    its worst step and the most trusted traces are kept; lower is better. In parentheses, the area
    under each curve. InStep: mean of three seeds; ReProbe: released probe.}
  \label{fig:abstention}
\end{figure}
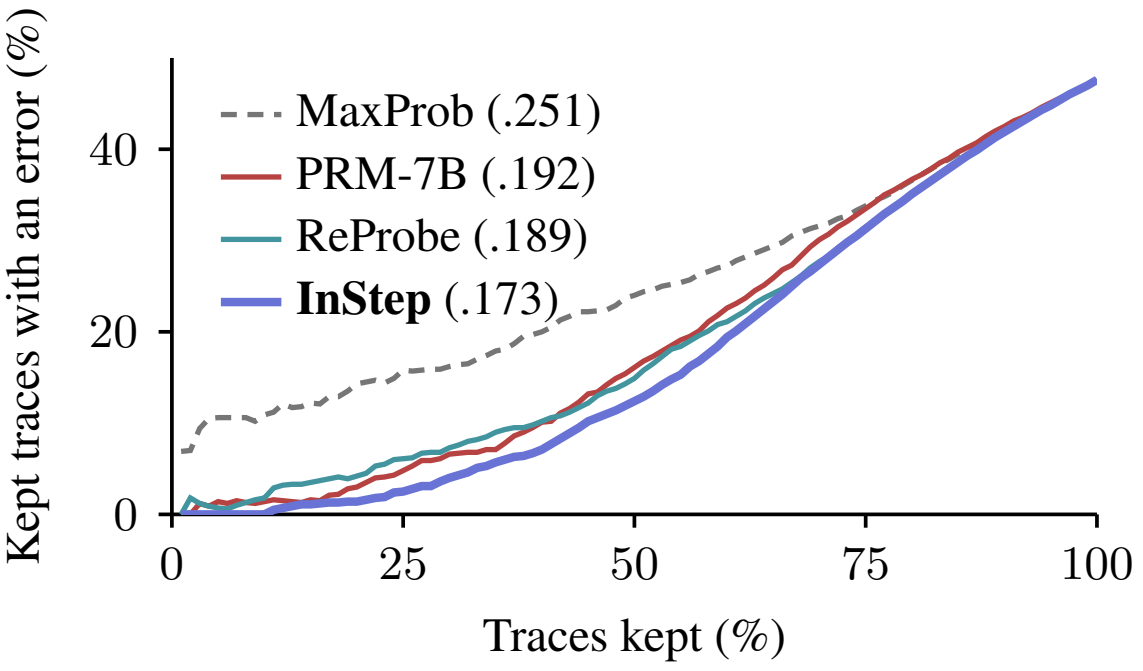

\begin{table*}[tb]
  \centering
  {\footnotesize
  \setlength{\tabcolsep}{3.5pt}
  \renewcommand{\arraystretch}{0.95}
  \fitpage{\begin{tabular}{l ccc ccc ccc ccc}
\toprule
 & \multicolumn{3}{c}{PR-AUC$\uparrow$} & \multicolumn{3}{c}{AUROC$\uparrow$} & \multicolumn{3}{c}{F1$\uparrow$, val.\ thr.} & \multicolumn{3}{c}{F1$\uparrow$, oracle} \\
\cmidrule(lr){2-4} \cmidrule(lr){5-7} \cmidrule(lr){8-10} \cmidrule(lr){11-13}
Method & ID & OOD & All & ID & OOD & All & ID & OOD & All & ID & OOD & All \\
\midrule
Always incorrect & -- & -- & -- & .500 & .500 & .500 & .207 & .520 & .403 & .207 & .520 & .403 \\
\midrule
\multicolumn{13}{@{}l}{\footnotesize\bfseries\color{black!55}Uncertainty scores} \\
MaxProb & .174 & .418 & .326 & .559 & .541 & .548 & .190 & .362 & .297 & .228 & .544 & .426 \\
P(No), prompted$^{\ast}$ & .393 & .564 & .500 & .817 & .708 & .749 & .424 & .540 & .497 & .449 & .610 & .550 \\
\addlinespace[3pt]
\multicolumn{13}{@{}l}{\footnotesize\bfseries\color{black!55}Process reward models} \\
Qwen2.5-Math-7B-PRM800K & .500 & .594 & .559 & .818 & .753 & .778 & .470 & .497 & .487 & .516 & .627 & .585 \\
Qwen2.5-Math-PRM-7B & .514 & .595 & .565 & .830 & .747 & .778 & .522 & .549 & .539 & .528 & .626 & .589 \\
\addlinespace[3pt]
\multicolumn{13}{@{}l}{\footnotesize\bfseries\color{black!55}ReProbe} \\
ReProbe (DS), released & .488 & .639 & .582 & .839 & .783 & .804 & .484 & .602 & .558 & .515 & .636 & .591 \\
ReProbe (DS), retrained & .487 & .652 & .590 & .834 & \underline{.793} & .808 & .463 & .609 & .554 & .508 & .645 & .594 \\
\midrule
\multicolumn{13}{@{}l}{\footnotesize\bfseries\color{black!55}Ours} \\
\rowcolor{oursrow}\textbf{InStep} (PRM800K) & .503 & .663 & .603 & .831 & .786 & .803 & .489 & .631 & .578 & .519 & .651 & .602 \\
\rowcolor{oursrow}\textbf{InStep} (self) & \textbf{.584} & \textbf{.693} & \textbf{.652} & \textbf{.884} & \textbf{.830} & \textbf{.850} & \textbf{.538} & \underline{.643} & \underline{.604} & \textbf{.575} & \textbf{.679} & \textbf{.640} \\
\rowcolor{oursrow}\textbf{InStep} (DS) & \underline{.573} & \underline{.692} & \underline{.647} & \underline{.883} & \textbf{.830} & \underline{.849} & \underline{.535} & \textbf{.665} & \textbf{.616} & \underline{.571} & \underline{.677} & \underline{.637} \\
\bottomrule
\end{tabular}
}\par}
  \caption{ReProbe benchmark on Qwen3-8B beyond PR-AUC, for the methods we score ourselves, with the two PRMs that have the highest overall PR-AUC in Table~\ref{tab:reprobe-qwen3-8b}, averaged
    over the three in-domain (ID) sets, the five out-of-domain (OOD) sets and all eight, as in
    Table~\ref{tab:reprobe-qwen3-8b}. F1 of the incorrect class at the threshold that maximises F1 on the validation
    split (defined in Appendix~\ref{app:additional}), and at the best threshold per set (oracle). InStep and the retrained ReProbe: mean of
    three seeds. PR-AUC as in Table~\ref{tab:reprobe-qwen3-8b}, so MaxProb, the two PRMs and the released ReProbe carry
    the values printed by ReProbe~\citep{ni2026reprobe}; AUROC and F1 come from our scoring on the released labels. $^{\ast}$Zero-shot prompt.}
  \label{tab:reprobe-metrics}
\end{table*}

\begin{table*}[t]
  \centering
  {\footnotesize
  \setlength{\tabcolsep}{4pt}
  \renewcommand{\arraystretch}{0.95}
  \fitpage{\begin{tabular}{l cccccccc c}
\toprule
Method & MATH & GSM8K & ProofNet & Trips & Meet. & Cal. & StrQA & SciQA & \textbf{All} \\
\midrule
\multicolumn{10}{@{}l}{\footnotesize\bfseries\color{black!55}Up to and including the first error} \\
\rowcolor{oursrow}\textbf{InStep} (self) & .887 & \underline{.932} & .777 & \underline{.815} & \textbf{.835} & .851 & \textbf{.796} & .880 & \textbf{.847} \\
\rowcolor{oursrow}\textbf{InStep} (DS) & \underline{.895} & .923 & .790 & \textbf{.817} & \underline{.824} & \textbf{.857} & \underline{.792} & .873 & \underline{.846} \\
Qwen2.5-Math-PRM-7B & \textbf{.910} & \textbf{.933} & \textbf{.887} & .775 & .773 & .804 & .756 & \textbf{.888} & .841 \\
Qwen2.5-Math-7B-PRM800K & .883 & .872 & \underline{.807} & .752 & .783 & .814 & .731 & .820 & .808 \\
ReProbe (self), released & .862 & .913 & .701 & .796 & .776 & .836 & .697 & \underline{.885} & .808 \\
ReProbe (DS), retrained & .863 & .880 & .706 & .790 & .795 & \underline{.852} & .675 & .858 & .802 \\
\addlinespace[3pt]
\multicolumn{10}{@{}l}{\footnotesize\bfseries\color{black!55}After the first error} \\
\rowcolor{oursrow}\textbf{InStep} (self) & .701 & \underline{.722} & .746 & \underline{.791} & \underline{.767} & \underline{.719} & \underline{.605} & .610 & \underline{.708} \\
\rowcolor{oursrow}\textbf{InStep} (DS) & \underline{.717} & \textbf{.731} & \underline{.759} & \textbf{.792} & \textbf{.768} & \textbf{.762} & \textbf{.631} & .597 & \textbf{.719} \\
Qwen2.5-Math-PRM-7B & .668 & .631 & .662 & .747 & .708 & .714 & .568 & \textbf{.640} & .667 \\
Qwen2.5-Math-7B-PRM800K & \textbf{.732} & .532 & \textbf{.776} & .766 & .696 & .708 & .580 & .580 & .671 \\
ReProbe (self), released & .636 & .668 & .513 & .759 & .722 & .709 & .560 & \underline{.624} & .649 \\
ReProbe (DS), retrained & .688 & .604 & .577 & .764 & .737 & \textbf{.762} & .569 & .583 & .660 \\
Qwen2.5-Math-PRM-7B, score carried forward & .600 & .498 & .652 & .619 & .624 & .543 & .502 & .530 & .571 \\
\addlinespace[3pt]
\% of incorrect steps after the first error & 75 & 76 & 69 & 89 & 87 & 76 & 61 & 63 & 82 \\
\bottomrule
\end{tabular}
}\par}
  \caption{AUROC ($\uparrow$) on Qwen3-8B per test set, on the steps up to and including the first error and on
    the steps after it. The first error is the first step that DeepSeek-R1 labels incorrect; traces
    without an error count in the first block. Score carried forward: a step gets the highest score
    the PRM gave up to that step. All: mean of the eight sets, except in the last row, where it is the share over all sets pooled. The (self) rows are those of Figure~\ref{fig:first-error-split}. ReProbe (self) is the probe released by ReProbe~\citep{ni2026reprobe}, and ReProbe (DS) the head we retrained on InStep's data. InStep and the retrained ReProbe: mean
    of three seeds. \textbf{Bold}: best; \underline{underlined}: second.}
  \label{tab:first-error}
\end{table*}

\begin{table*}[t]
  \centering
  {\footnotesize
  \setlength{\tabcolsep}{5pt}
  \renewcommand{\arraystretch}{1.02}
  \fitpage{\begin{tabular}{l ccc ccc cc ccc}
\toprule
 & \multicolumn{3}{c}{Math (ID)} & \multicolumn{3}{c}{Planning (OOD)} & \multicolumn{2}{c}{QA (OOD)} & \multicolumn{3}{c}{Average} \\
\cmidrule(lr){2-4} \cmidrule(lr){5-7} \cmidrule(lr){8-9} \cmidrule(lr){10-12}
Method & MATH & GSM8K & ProofNet & Trips & Meet. & Cal. & StrQA & SciQA & ID & OOD & \textbf{All} \\
\midrule
\multicolumn{12}{@{}l}{\footnotesize\bfseries\color{black!55}Uncertainty scores (no training)} \\
Random & .173 & .061 & .153 & .524 & .588 & .486 & .116 & .125 & .129 & .368 & .278 \\
MaxProb & .221 & .106 & .194 & .578 & .655 & .483 & .114 & .259 & .174 & .418 & .326 \\
MaxEntropy & .212 & .122 & .185 & .545 & .618 & .443 & .119 & .227 & .173 & .390 & .309 \\
Perplexity & .205 & .099 & .176 & .519 & .572 & .418 & .110 & .228 & .160 & .369 & .291 \\
Self-Certainty & .213 & .101 & .155 & .516 & .643 & .482 & .120 & .243 & .156 & .401 & .309 \\
CCP & .250 & .090 & .168 & .584 & .645 & .452 & .119 & .235 & .169 & .407 & .318 \\
P(True) & .164 & .059 & .172 & .535 & .608 & .490 & .126 & .263 & .132 & .404 & .302 \\
Semantic Entropy & .257 & .116 & .173 & .565 & .610 & .492 & .111 & .265 & .182 & .409 & .324 \\
Lexical Similarity & .250 & .119 & .170 & .569 & .603 & .490 & .120 & .254 & .180 & .407 & .322 \\
Degree Matrix & .227 & .089 & .147 & .534 & .597 & .484 & .107 & .258 & .154 & .396 & .305 \\
P(No), prompted$^{\ast}$ & .475 & .347 & .357 & .610 & .727 & .721 & .361 & .403 & .393 & .564 & .500 \\
\addlinespace[3pt]
\multicolumn{12}{@{}l}{\footnotesize\bfseries\color{black!55}Process reward models (separate model)} \\
Skywork-PRM-1.5B & .283 & .412 & .147 & .433 & .532 & .502 & .254 & .408 & .281 & .426 & .371 \\
H4-Qwen2.5-PRM-1.5B & .259 & .171 & .159 & .597 & .633 & .495 & .213 & .228 & .196 & .433 & .344 \\
Math-Shepherd-PRM-7B & .380 & .405 & .147 & .662 & .660 & .657 & .284 & .415 & .311 & .536 & .451 \\
RLHFlow-PRM-DeepSeek-8B & .289 & .540 & .136 & .583 & .579 & .504 & .390 & .518 & .322 & .515 & .442 \\
RLHFlow-PRM-Mistral-8B & .233 & .537 & .118 & .523 & .555 & .499 & .349 & .415 & .296 & .468 & .404 \\
Universal-PRM-7B & .534 & .624 & .329 & .730 & .753 & .691 & .328 & .330 & .496 & .566 & .540 \\
Qwen2.5-Math-7B-PRM800K & .586 & .613 & .301 & .708 & .768 & .727 & .362 & .404 & .500 & .594 & .559 \\
Qwen2.5-Math-PRM-7B & .531 & .702 & .310 & .711 & .757 & .745 & .334 & .429 & .514 & .595 & .565 \\
\addlinespace[3pt]
\multicolumn{12}{@{}l}{\footnotesize\bfseries\color{black!55}ReProbe (probe on stored states)} \\
ReProbe (self) & .558 & .673 & .264 & .799 & .819 & .785 & .381 & \textbf{.553} & .498 & .667 & .604 \\
ReProbe (DS) & .534 & .650 & .281 & .793 & .817 & .789 & .344 & .450 & .488 & .639 & .582 \\
\addlinespace[3pt]
\multicolumn{12}{@{}l}{\footnotesize\bfseries\color{black!55}Probes trained on InStep's data (our runs)} \\
ReProbe (DS), retrained & .568 & .626 & .266 & .800 & .831 & \underline{.809} & .340 & .481 & .487 & .652 & .590 \\
Last-token probe (DS) & .576 & .585 & .276 & .793 & .803 & .758 & .410 & \underline{.541} & .479 & .661 & .593 \\
\midrule
\multicolumn{12}{@{}l}{\footnotesize\bfseries\color{black!55}Ours} \\
\rowcolor{oursrow}\textbf{InStep} (self) & \underline{.611} & \textbf{.735} & \textbf{.405} & \underline{.822} & \textbf{.855} & .795 & \underline{.467} & .526 & \textbf{.584} & \textbf{.693} & \textbf{.652} \\
\rowcolor{oursrow}\textbf{InStep} (DS) & \textbf{.614} & \underline{.719} & \underline{.387} & \textbf{.824} & \underline{.848} & \textbf{.820} & \textbf{.468} & .500 & \underline{.573} & \underline{.692} & \underline{.647} \\
\addlinespace[2pt]
\scriptsize $\Delta$ best InStep vs. best other row & \scriptsize \textcolor{gaincol}{+.028} & \scriptsize \textcolor{gaincol}{+.033} & \scriptsize \textcolor{gaincol}{+.048} & \scriptsize \textcolor{gaincol}{+.024} & \scriptsize \textcolor{gaincol}{+.024} & \scriptsize \textcolor{gaincol}{+.011} & \scriptsize \textcolor{gaincol}{+.058} & \scriptsize \textcolor{errcol}{$-$.027} & \scriptsize \textcolor{gaincol}{+.070} & \scriptsize \textcolor{gaincol}{+.026} & \scriptsize \textcolor{gaincol}{+.048} \\
\bottomrule
\end{tabular}
}\par}
  \caption{Table~\ref{tab:reprobe-qwen3-8b} per test set.  PR-AUC ($\uparrow$) of incorrect-step detection on the ReProbe benchmark (Qwen3-8B): three in-domain
    (ID) math sets, five out-of-domain (OOD) planning and QA sets, and their averages. Printed rows
    are from ReProbe's Table~1. Our runs: the two probes trained on InStep's data and $^{\ast}$a
    prompted P(No), which is not the P(True) row (Section~\ref{sec:setup-baselines}). self, DS: label source. \textbf{Bold}: best; \underline{underlined}:
    second. Seed standard deviation of InStep's All: 0.002 (self), 0.004 (DS).}
  \label{tab:reprobe-qwen3-8b-sets}
\end{table*}

\paragraph{Beyond PR-AUC.} The overall PR-AUC averages sets whose share of incorrect steps runs from
9\% to 59\%, so Table~\ref{tab:reprobe-metrics} adds AUROC, which does not depend on that share, and
F1 at a threshold. InStep keeps its lead on both, with 0.849 AUROC against 0.808 for the retrained
ReProbe and 0.778 for the PRMs, and 0.616 F1 at the validation threshold against 0.403 for a
verifier that flags every step. This threshold is chosen once per method and seed, as the one that maximises F1 on the validation split, and is then applied unchanged to the eight test sets. The validation split holds 497 PRM800K problems of ReProbe's training traces, that is 1{,}491 traces and 8{,}894 steps labelled by DeepSeek-R1 on Qwen3-8B. They are split off by problem, and neither InStep (DS and self) nor the retrained ReProbe trains on them. Since this split is math only, its threshold does not
always transfer. On Qwen3-1.7B, InStep's F1 at that threshold is 0.468 against 0.489 for ReProbe's
released probe, although its oracle F1 is higher (0.522 against 0.507), with the loss on StrategyQA
and ScienceQA. On Phi-4, over its five released sets, it is 0.394 against 0.401 for Qwen2.5-Math-PRM-7B, again with a higher oracle F1 (0.448 against 0.420).

\paragraph{Model size.} The three Qwen3 sizes of Table~\ref{tab:size} do not form one controlled sweep, as their traces and label sources differ, so the drop of both probes from 8B to 32B need not come from size.

\paragraph{ScienceQA.} ScienceQA is the one set where a printed row beats InStep, and only ReProbe's
probe with self labels does (0.553 against 0.526; with DeepSeek-R1 labels InStep leads, 0.500 against
0.450). Of its 500 questions, 68 refer to information that ReProbe's prompt does not contain, such as a
background text or an image, and these are far more error-prone, with
37\% of their steps labelled incorrect against 7\% for the rest. With self labels and one seed, InStep
leads on the 432 self-contained questions (0.455 PR-AUC against 0.409) and trails on the 68 others
(0.687 against 0.702). ReProbe gives every step of the unanswerable
questions a higher score, correct steps included, which raises its pooled PR-AUC without making
it better at finding the wrong step.

\paragraph{Label source.} The source of InStep's labels matters little, as long as the labels suit the evaluation.
On ReProbe's benchmark, labelled by DeepSeek-R1 on the model's own traces, InStep trained on the
model's own labels (0.652) and on DeepSeek-R1's (0.647) are level ($-0.005$ [$-0.011$, $+0.003$]), and
ReProbe's two probes are close as well (0.604 and 0.582). PRM800K's human labels, written on GPT-4's traces, give
0.603, 0.044 [0.027, 0.059] below DeepSeek-R1 labels, which is still 0.038 above
Qwen2.5-Math-PRM-7B. On ProcessBench, whose labels are human and whose solutions
come from other models, the order turns around. PRM800K labels give 0.949 AUROC, DeepSeek-R1 labels
0.935 ($-0.014$ [$-0.018$, $-0.010$]) and self labels 0.930. The best labels are those closest to the
traces and the annotator of the evaluation.

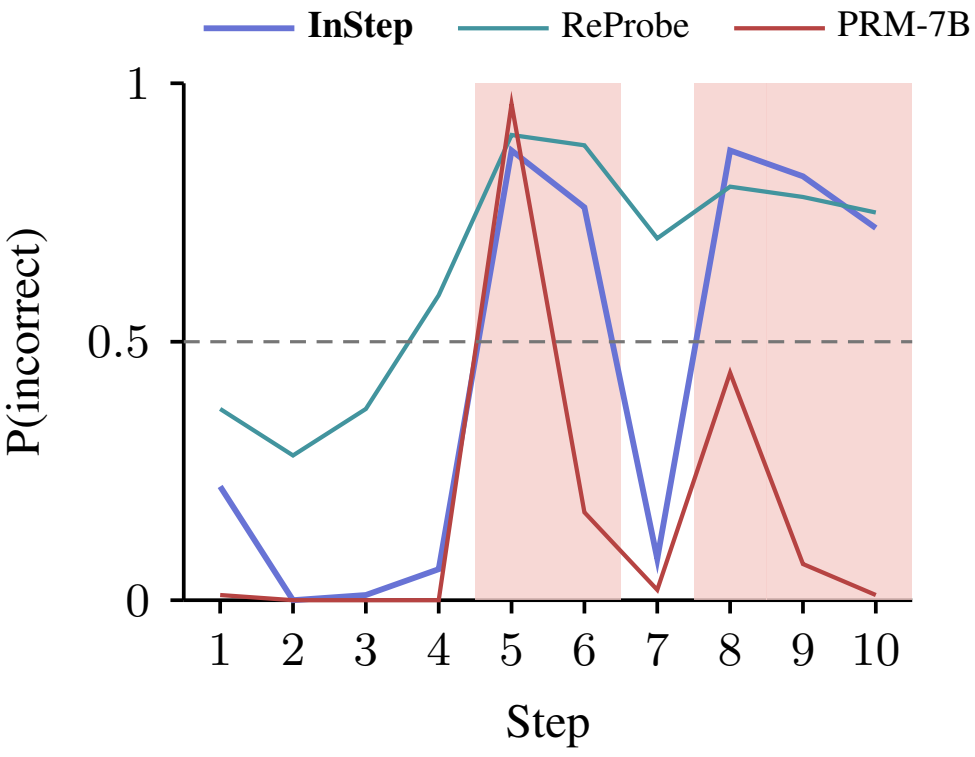
\begin{figure*}[tb]
  \centering
  \begin{minipage}[c]{0.40\textwidth}
  \begin{tikzpicture}
  \begin{axis}[width=\linewidth, height=5.0cm, tick label style={font=\footnotesize}, label style={font=\small},
    xmin=0.5, xmax=10.5, ymin=0, ymax=1, xtick={1,...,10}, ytick={0,0.5,1}, clip=false,
    xlabel={Step}, ylabel={P(incorrect)},
    legend style={font=\scriptsize, draw=none, fill=none, at={(0.0,1.03)}, anchor=south west, legend columns=3,
      /tikz/every even column/.append style={column sep=6pt}}, legend cell align=left]
  \foreach \s in {5,6,8,9,10} {\edef\t{\noexpand\fill[errfill, opacity=0.8] (axis cs:\s-0.5,0) rectangle (axis cs:\s+0.5,1);}\t}
  \addplot[instepdark, line width=1.1pt] coordinates {(1,.22) (2,.00) (3,.01) (4,.06) (5,.87) (6,.76) (7,.08) (8,.87) (9,.82) (10,.72)};
  \addlegendentry{\textbf{InStep}}
  \addplot[rpcol, line width=0.8pt] coordinates {(1,.37) (2,.28) (3,.37) (4,.59) (5,.90) (6,.88) (7,.70) (8,.80) (9,.78) (10,.75)};
  \addlegendentry{ReProbe}
  \addplot[prmcol, line width=0.8pt] coordinates {(1,.01) (2,.00) (3,.00) (4,.00) (5,.96) (6,.17) (7,.02) (8,.44) (9,.07) (10,.01)};
  \addlegendentry{PRM-7B}
  \addplot[neutraldark, densely dashed, line width=0.6pt, domain=0.5:10.5, samples=2, forget plot] {0.5};
  \end{axis}
  \end{tikzpicture}
  \end{minipage}\hfill
  \begin{minipage}[c]{0.57\textwidth}
  \scriptsize
  \newcommand{\bad}[1]{\textcolor{errcol}{#1}}
  \begin{tabular}{@{}r@{\hspace{4pt}}p{0.93\linewidth}@{}}
    1 & Consider $g(x) = f'(x) - 2f(x)$, which we aim to show is negative for all $x$. \\
    2 & Compute the first derivative of $g$, yielding $g'(x) = f''(x) - 2f'(x)$. \\
    3 & Compute the second derivative of $g$, yielding $g''(x) = f'''(x) - 2f''(x)$. \\
    4 & Use the given condition $f'''(x) \le f(x)$ to substitute into $g''(x)$, obtaining $g''(x) \le f(x) - 2f''(x)$. \\
    \bad{5} & \bad{Observe that $f(x) - 2f''(x) = -g''(x)$, so this implies $-g''(x) \le f(x) - 2f''(x)$.} \\
    \bad{6} & \bad{Rearranging, we find $g''(x) \ge 2f''(x) - f(x)$.} \\
    7 & Assume for contradiction that there exists some $x_0$ such that $f'(x_0) \ge 2f(x_0)$, so $g(x_0) \ge 0$. \\
    \bad{8} & \bad{Since $g(x)$ is smooth and $g''(x) \ge 2f''(x) - f(x)$, and $f''(x)$ is positive, this would eventually lead to $g(x)$ increasing, contradicting the assumption that $g(x_0) \ge 0$.} \\
    \bad{9} & \bad{Therefore, $f'(x) < 2f(x)$ for all $x$, as desired.} \\
    \bad{10} & \bad{Answer: $f'(x) < 2f(x)$ for all $x$.} \\
  \end{tabular}
  \end{minipage}
  \caption{One trace from ReProbe's ProofNet test set on Qwen3-8B, with each verifier's probability
    that the step is incorrect (left) and the steps (right). The question asks to show that $f'(x) < 2f(x)$ for all $x$ when $f$ has a
    continuous third derivative, $f, f', f'', f'''$ are positive and $f'''(x) \le f(x)$. Step~5 is the
    first error ($-g''(x) = 2f''(x) - f'''(x)$, not $f(x) - 2f''(x)$), and every step after it but
    step~7 is labelled incorrect by DeepSeek-R1 (red). A step is flagged above 0.5 (dashed line).
    InStep and ReProbe are trained with self labels; PRM-7B is Qwen2.5-Math-PRM-7B.}
  \label{fig:example}
\end{figure*}

\paragraph{An example trace.} Figure~\ref{fig:example} follows one ProofNet proof step by step. InStep
flags the five incorrect steps and none of the five correct ones, and it drops back to 0.08 on step~7,
a valid move in the middle of the faulty argument. Qwen2.5-Math-PRM-7B flags the first error with
0.96 and then lets every later incorrect step pass. ReProbe flags every incorrect step too, but also
two correct ones.

\end{document}